\documentclass[letterpaper,journal]{IEEEtran}
\usepackage{amsmath,amsfonts}
\usepackage{algorithmic}
\usepackage{algorithm}
\usepackage{array}
\usepackage[caption=false,font=normalsize,labelfont=sf,textfont=sf]{subfig}
\usepackage{textcomp}
\usepackage{stfloats}
\usepackage{url}

\usepackage{verbatim}
\usepackage{graphicx}
\usepackage{flushend}
\usepackage{listings}
\usepackage{multirow}
\usepackage{rotating}
\usepackage{tabularray}
\usepackage{soul}
\sethlcolor{yellow}
\usepackage{color}

\usepackage[
    backend=biber,
    style=ieee,
    maxcitenames=2,
    mincitenames=2,
    maxbibnames=5
]{biblatex}
\DeclareFieldFormat{url}{}
\DeclareFieldFormat{urldate}{}
\DeclareFieldFormat[online]{url}{\bibstring{url}\addcolon\space\url{#1}\nopunct}
\DeclareFieldFormat[online]{urldate}{\bibstring{urlseen}\space#1}
\DeclareFieldFormat{note}{}
\AtBeginBibliography{\fontsize{8}{9.6}\selectfont}

\begin{document}

\title{Leveraging Large Multimodal Models for Road Safety Assessment: \\Data Mining and Risk Profiling Using Street-Level Imagery}

\author{Zhi~Hern~Tom\textsuperscript{1,*}, Seyed~Sina~Mohri\textsuperscript{2},
  Neema~Nassir\textsuperscript{1}, Hadi~Ghaderi\textsuperscript{2},
  and Shanika~Karunasekera\textsuperscript{3}\\[5pt]
  {\small
  \begin{tabular}{@{}c@{}}
    \textsuperscript{1}Department of Infrastructure Engineering, The University of Melbourne, Melbourne, VIC, Australia\\
    \textsuperscript{2}Department of Management and Marketing, Swinburne University of Technology, Victoria, Australia\\
    \textsuperscript{3}School of Computing and Information Systems, The University of Melbourne, Melbourne, VIC, Australia\\[2pt]
    \textsuperscript{*}Corresponding author: Zhi Hern Tom (\texttt{zhihern.tom@student.unimelb.edu.au})
  \end{tabular}}}
\IEEEaftertitletext{\vspace{-1\baselineskip}}

\markboth{Preprint}{Preprint}

\maketitle

\begin{abstract}
Proactive road safety management is constrained by reliance on historical crash data, which lacks the granular environmental detail needed for pre-emptive risk assessment. While street-level imagery (SVI) offers a rich and underused data source, existing supervised feature-extraction methods are resource-intensive and dependent on inflexible, purpose-built computer vision models. This research introduces a framework that leverages the zero-shot capabilities of a Large Multimodal Model (LMM) to extract semantically rich road safety indicators automatically and at scale. Applied to Sunbury, Victoria, the framework extracted fifteen road features from bi-directional SVI using a schema-driven prompt ontology. Five-run repeatability checks and agreement with one annotator on 972 selected pairs across five zero-shot LMMs, zero-shot CLIP, and supervised vision baselines quantified stability and annotator concordance. These features were integrated into Machine Learning (ML) models to evaluate severity-weighted crash cost (TWCC, XGBoost test $R^2 = 0.72$ in Sunbury and replication $R^2 = 0.70$ in Gisborne) and binary injury-crash occurrence across Sunbury, Gisborne, and three external town samples in the UK, Germany, and the US (direct-transfer retrospective ranking AUC gains of 0.094 to 0.168 over road functional type). SHAP-based explainability showed distinct predictive association profiles across road classes and overlapping intersections without claiming causal effects. The framework offers a scalable approach (list-price inference USD 0.36 to 6.72 per 1,000 image pairs, excluding image acquisition and audit) for enriching road datasets and supporting proactive safety diagnostics.
\end{abstract}


\section{Introduction}
\IEEEPARstart {R}{oad} traffic crashes continue to impose a staggering and persistent toll on global public health and economic stability, culminating in an estimated 1.19 million fatalities in 2021 alone \cite{who_global_2023}. In Australia, this challenge is intensifying: the total number of road fatalities has increased by 22.2 per cent since 2021, and pedestrian fatalities have grown by 48.6 per cent over the same period \cite{bureau_of_infrastructure_and_transport_research_economics_road_2025}. These figures motivate a sustained search for more proactive and data-driven road safety strategies. Central to such efforts is the development of robust crash prediction models, which have traditionally relied on historical crash records and real-time traffic sensor data to identify high-risk locations \cite{mehdizadeh_review_2020}\cite{cai_new_2024}. While foundational, these data sources frequently fail to capture the granular, static environmental factors of the roadway itself such as the quality of infrastructure, the visibility of signage, and complex geometric layouts all of which are critical determinants of crash risk.

To overcome these limitations, researchers have increasingly turned to street-level imagery as a rich and accessible source of information on the built road environment \cite{marcillo_systematic_2022}. Extracting meaningful variables from such a vast visual dataset, however, presents a significant methodological bottleneck. Current supervised approaches typically rely either on painstaking manual annotation or on bespoke CV models trained to detect a limited and predefined set of objects (e.g., traffic lights, potholes) \cite{faden_multivariate_2024}. While pretrained vision foundation models such as CLIP~\cite{radford_learning_2021} and DINOv2~\cite{oquab_dinov2_2024} offer zero-shot matching or transferable embeddings, bespoke detectors remain rigid, hard to scale, and unable to infer contextual hazards beyond object recognition. For example, interpreting a ``confusing intersection'' or recognising that an ``overgrown footpath'' directly elevates pedestrian risk by forcing pedestrians onto the road. There is therefore a clear and pressing need for a methodology that enables a more flexible, scalable, and context-aware analysis of the visual road environment.

This challenge is further compounded by a more fundamental data problem. It is well established that the geometry and layout of streets significantly influence the frequency and severity of crashes \cite{hosseinpour_exploring_2014}\cite{wang_effects_2023}. However, the foundational datasets that capture these features are often incomplete or entirely unavailable in developing countries \cite{hyder_monitoring_2017}\cite{berhanu_examining_2023}. Even in developed nations, maintaining the currency of these datasets is a costly and labour-intensive exercise for councils and transport agencies, particularly given that street geometries are frequently subject to change. This reality highlights a key motivation for our work . The combination of street-level imagery with advanced analytical models offers a practical and scalable pathway to augment or create these essential datasets. Such a method could provide a near-complete and contemporary view of the road network, offering invaluable insights into how the geometry of streets affects safety in data-scarce environments where such insights are needed most. A critical gap therefore exists for a scalable, flexible and semantically aware method of mining road safety intelligence from visual data.

Our research argues that the recent emergence of LMMs offers a viable solution to this challenge. LMMs integrate the sophisticated reasoning of large language models combined with powerful image recognition, enabling a profound understanding of visual content through natural language prompts. This allows for powerful zero-shot querying, in which the model can identify and describe a virtually limitless range of objects, attributes, and complex scenes without task-specific training. For road safety, this capability unlocks the potential to move beyond simple object counting towards a more holistic and qualitative assessment of the road environment, all at an unprecedented scale and level of detail.

In this study, we propose and evaluate a framework that uses LMMs for the automated data mining and variable extraction of street-level imagery for road environment safety assessment. Our primary objectives are (1) to develop a method for querying street view images with natural language prompts to extract safety relevant road attributes, (2) to validate the extracted features against historical crash outcomes by integrating these LMM variables into predictive models for severity weighted crash cost and binary injury crash occurrence, and (3) to examine how different categories of visual features contribute to those fitted models across road classes.

The primary contribution of this work is the development of a novel framework that systematically applies the zero-shot capabilities of LMMs to automatically extract semantically rich road safety indicators from street-level imagery. This framework advances road safety analytics by transitioning from rigid, object-centric feature engineering toward a flexible, semantic approach to understanding the road environment. It is important to note that the primary objective of this study is the automated assessment of roadway infrastructure, rather than the development of a comprehensive crash prediction model. The predictive modelling undertaken in this study serves specifically as an empirical validation step. By using historical crash data as a benchmark, we aim to demonstrate that the semantic features extracted by the LMM possess genuine, quantifiable relevance to road safety outcomes. By leveraging big data and crowdsourced imagery (e.g. Google Street View), it provides a scalable methodology to systematically enrich safety datasets and enable proactive safety interventions and efficient infrastructure improvement initiatives. The remainder of this paper details our methodology, presents the results of our case study, and discusses the implications of LMMs for the future of proactive road safety management.

\section{Literature Review}
\subsection{The Data-Driven Imperative in Roadway Safety Assessment}
The foundational approach to road safety analytics has been the development of Safety Performance Functions (SPFs), typically through the use of Negative Binomial (NB) regression to model crash counts as a function of traffic volume and basic road geometry \cite{gayah_estimating_2021}\cite{khattak_estimation_2021}. While effective for network-level screening, these parametric models are limited by restrictive functional form assumptions and are highly susceptible to unobserved heterogeneity, which can bias risk estimates \cite{zou_analyzing_2014}. The subsequent adoption of ML methods, such as Random Forests and Gradient Boosting, has partially addressed these issues by capturing complex and non-linear relationships within the data \cite{nikolaou_comparing_2023}\cite{iranmanesh_identifying_2022}.

Despite these algorithmic advances, a consensus has emerged that the primary constraint on predictive accuracy is not the choice of model but rather a fundamental problem of data dependency \cite{imprialou_crash_2019}. Both statistical and ML approaches are fundamentally limited by their reliance on coarse and often incomplete roadway inventories. The absence of granular data on crucial environmental factors, such as pavement condition, signage visibility, sightline obstructions, and roadside hazards prevents any model from fully capturing the determinants of crash risk. Consequently, the research frontier has shifted towards sourcing more detailed data to better characterise the road environment.

\subsection{The Methodological Bottleneck of Visual Data Mining}
Street-level imagery offers a vast and accessible repository of the high-resolution environmental data required to address this gap. However, extracting this information at scale presents a significant methodological bottleneck. The established gold standard, manual auditing, provides unparalleled semantic richness and contextual awareness but is fundamentally unscalable due to its high cost and considerable time requirements \cite{quistberg_multilevel_2015}. In response, automated CV techniques, primarily object detection and semantic segmentation, have been developed in order to provide scalable feature extraction \cite{abdollahi_integrated_2021}\cite{soilan_safety_2018}.
These conventional supervised CV methods, however, are hampered by a critical limitation. They are inherently ``closed-vocabulary'' systems. They are critically dependent on massive and manually annotated datasets, and they can only identify the specific, predefined features on which they were trained \cite{gao_feature_2020}. Pretrained vision foundation models such as CLIP~\cite{radford_learning_2021} (zero-shot text-image matching) and DINOv2~\cite{oquab_dinov2_2024} (general-purpose visual embeddings) narrow this gap, though structured multi-attribute scoring still benefits from language reasoning. A task-specific detector trained to detect potholes cannot be asked to identify faded line markings without a new and costly cycle of data collection, annotation, and retraining. This semantic inflexibility makes them ill-equipped to handle the immense diversity of the real-world road environment and currently incapable of identifying complex concepts. As a consequence of this core problem, the field has been facing an inevitable trade-off, where one can have either rich semantic understanding (manual auditing) or scale (conventional CV), but not both simultaneously and efficiently.

\subsection{A Paradigm Shift: Semantic Reasoning with Large Multimodal Models}
The recent emergence of LMMs represents a paradigm shift that directly addresses this long-standing bottleneck \cite{yin_multimodal_2023}. By integrating sophisticated visual perception with the reasoning faculties of Large Language Models, LMMs can interpret complex visual scenes through the medium of natural language, which enables powerful zero-shot, open-vocabulary querying, where a model can identify and describe a virtually limitless range of objects, attributes, and scenes from a single prompt, thereby obviating the need for task-specific training and annotated datasets \cite{liang_comprehensive_2024}.

State-of-the-art LMMs have further advanced this capability by enabling advanced visual reasoning and, crucially for this research, the ability to return their analysis in a structured and analysis-ready format such as JSON \cite{team_gemini_2024}\cite{fu_challenger_2023}. The capacity to generate structured output transforms the model from a simple classifier into a scalable and automated data annotation engine. It effectively dissolves the methodological bottleneck by combining the semantic richness of human auditing with the scalability of automated systems, thereby offering a viable pathway to mine the vast, latent information contained within street-level imagery efficiently and at scale.

\subsection{Synthesis and Research Gap}
Roadway risk assessment methodologies have undergone a distinct evolution, transitioning from conventional statistical modelling to more sophisticated ML paradigms. Despite this advancement, both approaches remain fundamentally constrained by their reliance on macroscopic and low-granularity data, which fails to capture the nuanced environmental characteristics that precipitate crash events. Street-level imagery offers a high-resolution data source with the potential to overcome this limitation, yet its integration into safety analytics has been historically hampered by a critical methodological bottleneck. Established visual data analysis methods present an intractable trade-off because manual audits provide the requisite semantic depth but are prohibitively resource-intensive, whereas traditional CV techniques offer scalability but lack the capacity for nuanced and contextual interpretation. The recent emergence of LMMs presents a transformative pathway to resolve this issue. By concurrently processing visual and textual data, LMMs offer an unprecedented capability for scalable and semantically rich analysis of the built environment, positioning them as a robust technological solution to this long-standing challenge in proactive road safety.

However, the translation of this technological potential into empirically validated road safety applications remains largely unrealised, which represents a critical research gap. The systematic application and rigorous validation of LMMs for network-level safety assessment are still in their nascent stages. The field consequently lacks a comprehensive and scalable framework that:
\begin{enumerate}
    \item Develops and deploys a structured, schema-driven feature ontology with which to systematically mine a diverse set of quantifiable safety variables from street-level imagery using an LMM.
    \item Validates these LMM extracted visual variables against historical severity weighted crash cost and binary injury crash occurrence outcomes.
    \item Examines how specific categories of visual attributes associate with fitted crash predictions across functional road classes and junctions.
\end{enumerate}

This paper addresses this gap by proposing and validating an automated LMM framework for visual road environment safety assessment, tested empirically against historical crash outcomes to move from coarse roadway inventories towards detailed visual safety analysis.

\section{Methodology}

\begin{figure}[htbp]
\centering
\includegraphics[width=0.68\linewidth]{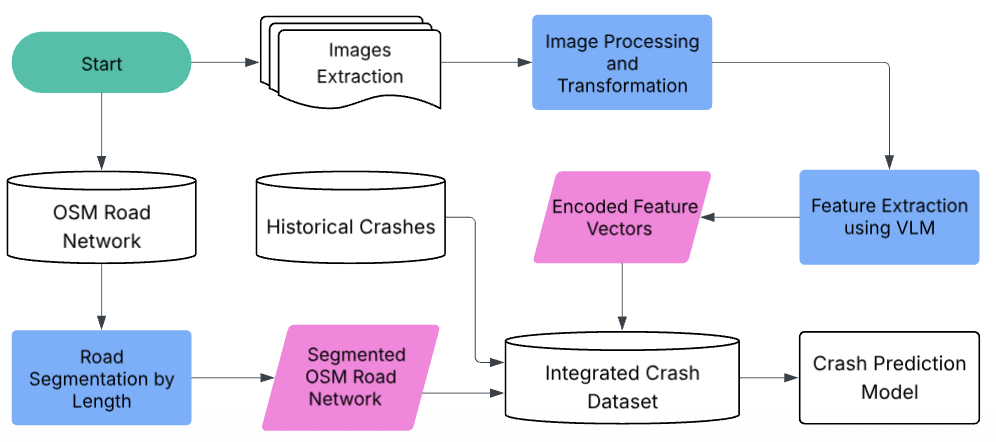}
\caption{Methodology Flowchart}
\label{fig:method_flowchart}
\end{figure}

The methodological framework tests whether visual road attributes extracted automatically from street level imagery by an LMM provide predictive signal for two historical crash outcomes, namely severity weighted crash cost and binary injury crash occurrence. While these features could readily be combined with traditional variables such as traffic volume, conflict points, and other exposure factors, the specific aim of this research is to validate the predictive relevance of the extracted roadway features for safety assessment. The workflow has four stages shown in Figure~\ref{fig:method_flowchart}, covering (1) acquisition and spatial alignment of crash records and imagery, (2) schema driven visual feature extraction with Google Gemini, (3) fitting predictive models for crash cost and crash occurrence from the extracted variables, and (4) evaluating model performance, external transfer ranking, and feature attributions.

\subsection{Data Sources and Network Segmentation}

\begin{figure}[htbp]
  \centering
  \includegraphics[width=0.98\linewidth]{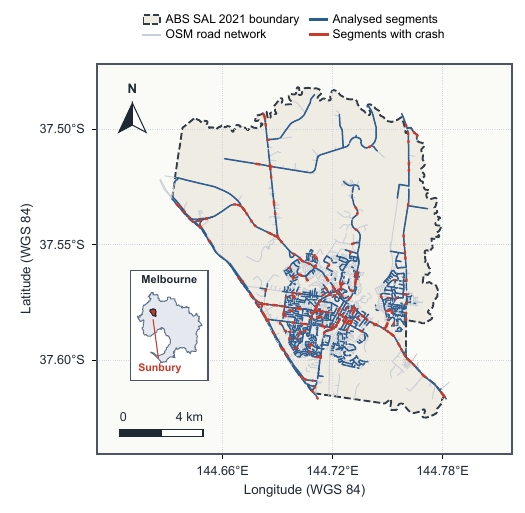}
  \caption{Study-area map of Sunbury, Victoria, Australia}
  \label{fig:sunbury}
\end{figure}

\subsubsection{Study Area and Crash Data}
The geographical scope of this research is the suburb of Sunbury in Victoria, Australia (Figure~\ref{fig:sunbury}). This area presents a heterogeneous road environment, encompassing residential streets, arterial roads and highways, and thereby provides a diverse sample of conditions for model development and testing. Two primary data sources were utilised:
\begin{itemize}
    \item \textbf{Crash Data:} A historical crash dataset spanning the period 2012--2024 was sourced from Victorian Road Crash Data (Department of Transport and Planning Victoria). The data include all police-reported incidents within the Sunbury region, with each record geocoded to a precise latitude and longitude.
    \item \textbf{Road Network Geometry:} The underlying topology of the road network was derived from OpenStreetMap (OSM), a globally recognised, open-source geospatial database, bounded by the Australian Bureau of Statistics (ABS) Suburbs and Localities (SAL) 2021 polygon. All publicly accessible road centrelines within the study area were extracted as linestring features.
\end{itemize}

\begin{figure}[htbp]
  \centering
  \includegraphics[width=0.85\linewidth]{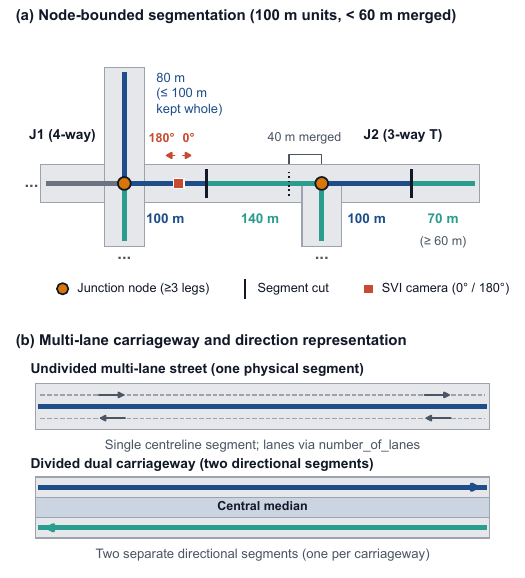}
  \caption{Node-bounded road network segmentation and carriageway representation. (a) Routing-graph links terminate at junction nodes ($\ge 3$ incident legs) and split into 100-metre segments. Trailing residuals under 60\,m merge into the preceding unit, edges of 100\,m or less stay whole, and short connectors under 15\,m are excluded (yielding 15--160\,m units). (b) Undivided multi-lane roads merge into one physical centreline segment (lanes via \textit{number\_of\_lanes}), whereas divided dual carriageways remain separate directional segments.}
  \label{fig:segmentation}
\end{figure}

\subsubsection{Network Segmentation and Crash Aggregation}
To create discrete and spatially consistent analytical units, routing-graph road linestrings terminating at junction nodes were systematically partitioned into contiguous 100-metre segments (Figure~\ref{fig:segmentation}a). This length was chosen as a trade-off between two competing objectives. It is sufficiently granular to capture the highly localised environmental and infrastructural characteristics that influence safety, yet long enough to pinpoint specific locations with elevated crash risk \cite{nair_hybrid_2022}.

A challenge in automated segmentation is the handling of residual linestring portions. To address this, a merging rule was instituted in which any final truncated segment that resulted from the partitioning process was less than 60 metres in length, it was programmatically merged with the preceding 100-metre segment (while edges of 100 metres or less remained whole). This rule ensures viable analytical lengths and prevents statistical instability from overly short segments. Although this approach results in a small number of segments that are longer than 100 metres, it guarantees a more robust and uniform set of observations for the purposes of modelling.

Three structural rules clarify how intersections and carriageways are represented (Figure~\ref{fig:segmentation}). First, intersections are defined topologically as network vertices where at least three incident legs meet (covering T-, Y-, four-way, and multi-leg junctions). Because input links terminate at these point vertices, no segment crosses a junction, and short internal connectors or roundabout arcs under 15\,m are excluded (yielding 15--160\,m analysed units), while the LMM flag \textit{is\_intersection} (Table~\ref{tab:schema_crosswalk}) records whether views centre on a junction regardless of control type. Second, coincident opposite-direction edges of undivided multi-lane streets merge into one physical centreline segment representing a shared inspection location (lane count captured via \textit{number\_of\_lanes}), whereas divided dual carriageways separated by a physical median remain separate directional segments (Figure~\ref{fig:segmentation}b). Third, the primary pipeline splits node-bounded links from point junction vertices rather than excising standalone intersection polygons first, and lane-, movement-, and control-type disaggregation remain outside scope because crash records do not identify the travel lane.

Upon the finalisation of the network segments, historical crash records were spatially joined to their corresponding segment (nearest eligible segment of at least 15\,m within 10\,m, with equal sharing across distance ties within 0.5\,m such as junction-meeting links). From these joined 2012--2024 records, two distinct outcomes are analysed separately: severity-weighted crash cost (TWCC, Section~III-E) for primary Sunbury and Gisborne regression modelling, and binary injury-crash occurrence (any crash vs.\ none) for within-region and external-country ranking (Section~\ref{subsec:portability}).

\subsection{LMM-Based Visual Feature Extraction}

\begin{figure}[htbp]
  \centering
  \includegraphics[width=0.60\linewidth]{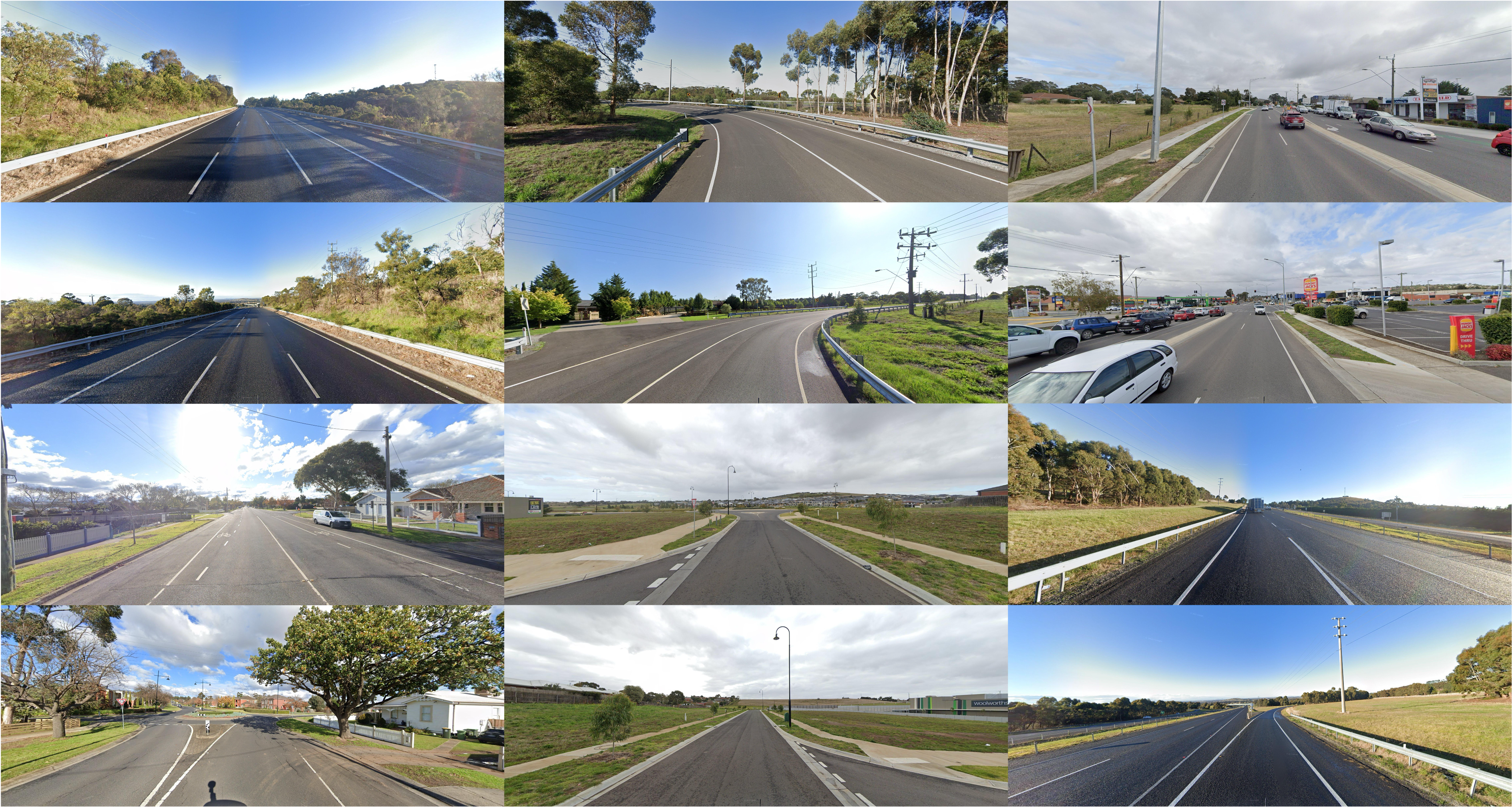}
  \caption{Six bi-directional image pairs (3 $\times$ 4) captured for a single OSM road segment. Each pair consists of a forward-facing view (top row of each pair) and a corresponding rear-facing view (bottom row, with a 180\textdegree{} offset).}
  \label{fig:svi_frontback}
\end{figure}

\begin{table}
\centering
\caption{Summary statistics of the variables}
\label{variables_summary_stats}
\resizebox{\linewidth}{!}{%
\begin{tblr}{
  width = \linewidth,
  rowsep = 0.5pt,
  colspec = {Q[435]Q[92]Q[92]Q[65]Q[92]Q[148]},
  cell{1}{2} = {c},
  cell{1}{3} = {c},
  cell{1}{4} = {c},
  cell{1}{5} = {c},
  cell{3}{2} = {c},
  cell{3}{3} = {c},
  cell{3}{4} = {c},
  cell{3}{5} = {c},
  cell{3}{6} = {c},
  cell{4}{2} = {c},
  cell{4}{3} = {c},
  cell{4}{4} = {c},
  cell{4}{5} = {c},
  cell{4}{6} = {c},
  cell{5}{2} = {c},
  cell{5}{3} = {c},
  cell{5}{4} = {c},
  cell{5}{5} = {c},
  cell{5}{6} = {c},
  cell{6}{2} = {c},
  cell{6}{3} = {c},
  cell{6}{4} = {c},
  cell{6}{5} = {c},
  cell{6}{6} = {c},
  cell{7}{2} = {c},
  cell{7}{3} = {c},
  cell{7}{4} = {c},
  cell{7}{5} = {c},
  cell{7}{6} = {c},
  cell{8}{2} = {c},
  cell{8}{3} = {c},
  cell{8}{4} = {c},
  cell{8}{5} = {c},
  cell{8}{6} = {c},
  cell{9}{2} = {c},
  cell{9}{3} = {c},
  cell{9}{4} = {c},
  cell{9}{5} = {c},
  cell{9}{6} = {c},
  cell{10}{2} = {c},
  cell{10}{3} = {c},
  cell{10}{4} = {c},
  cell{10}{5} = {c},
  cell{10}{6} = {c},
  cell{11}{2} = {c},
  cell{11}{3} = {c},
  cell{11}{4} = {c},
  cell{11}{5} = {c},
  cell{11}{6} = {c},
  cell{12}{2} = {c},
  cell{12}{3} = {c},
  cell{12}{4} = {c},
  cell{12}{5} = {c},
  cell{12}{6} = {c},
  cell{13}{2} = {c},
  cell{13}{3} = {c},
  cell{13}{4} = {c},
  cell{13}{5} = {c},
  cell{13}{6} = {c},
  cell{14}{2} = {c},
  cell{14}{3} = {c},
  cell{14}{4} = {c},
  cell{14}{5} = {c},
  cell{14}{6} = {c},
  cell{15}{2} = {c},
  cell{15}{3} = {c},
  cell{15}{4} = {c},
  cell{15}{5} = {c},
  cell{15}{6} = {c},
  cell{16}{2} = {c},
  cell{16}{3} = {c},
  cell{16}{4} = {c},
  cell{16}{5} = {c},
  cell{16}{6} = {c},
  cell{17}{2} = {c},
  cell{17}{3} = {c},
  cell{17}{4} = {c},
  cell{17}{5} = {c},
  cell{17}{6} = {c},
  cell{18}{2} = {c},
  cell{18}{3} = {c},
  cell{18}{4} = {c},
  cell{18}{5} = {c},
  cell{18}{6} = {c},
  cell{19}{2} = {c},
  cell{19}{3} = {c},
  cell{19}{4} = {c},
  cell{19}{5} = {c},
  cell{19}{6} = {c},
  cell{20}{2} = {c},
  cell{20}{3} = {c},
  cell{20}{4} = {c},
  cell{20}{5} = {c},
  cell{20}{6} = {c},
  cell{21}{2} = {c},
  cell{21}{3} = {c},
  cell{21}{4} = {c},
  cell{21}{5} = {c},
  cell{21}{6} = {c},
  cell{22}{2} = {c},
  cell{22}{3} = {c},
  cell{22}{4} = {c},
  cell{22}{5} = {c},
  cell{22}{6} = {c},
  hline{1,23} = {-}{0.08em},
  hline{2} = {-}{},
}
\textbf{Variable}                        & Mean  & Std   & Min & Max   & Avg. Std \\
\textbf{Dependent Variable}              &       &       &     &       &          \\
Total Weighted Crash                     & 2.33  & 17.56 & 0   & 480.6 & -        \\
\textbf{Independent Variable}            &       &       &     &       &          \\
Categorical Variable                     &       &       &     &       &          \\
\textit{is\_intersection}                & 0.25  & 0.43  & 0   & 1     & 0        \\
\textit{is\_motorway\_or\_freeway}       & 0.03  & 0.18  & 0   & 1     & 0        \\
\textit{is\_highway}                     & 0.18  & 0.39  & 0   & 1     & 0        \\
\textit{is\_ramp}                        & 0.01  & 0.09  & 0   & 1     & 0        \\
\textit{is\_arterial\_road}              & 0.11  & 0.31  & 0   & 1     & 0        \\
\textit{is\_local\_road}                 & 0.68  & 0.47  & 0   & 1     & 0        \\
Discrete Variable                        &       &       &     &       &          \\
\textit{number\_of\_lanes}               & 1.14  & 0.36  & 1   & 3     & 0.1      \\
Continuous Variable                      &       &       &     &       &          \\
\textit{visual\_clarity\_score}         & 84.96 & 9.31  & 20  & 100   & 1.9      \\
\textit{shoulder\_quality\_score}        & 61.87 & 24.9  & 0   & 100   & 3.2      \\
\textit{road\_curvature\_score}          & 18.48 & 13.01 & 0   & 90    & 2.5      \\
\textit{road\_surface\_cond\_score} & 83.73 & 10.08 & 15  & 100   & 1.7      \\
\textit{pavement\_marking\_score}        & 51.27 & 37.71 & 0   & 100   & 2.3      \\
\textit{footpath\_quality\_score}        & 41.62 & 40.58 & 0   & 100   & 1.7      \\
\textit{crosswalk\_quality\_score}       & 5.17  & 19.68 & 0   & 100   & 1.2      \\
\textit{access\_point\_safety\_score}    & 68.83 & 18.45 & 10  & 100   & 2.3      
\end{tblr}
}
\end{table}

\subsubsection{Multi-View Image Acquisition Protocol}
To construct a visual dataset that corresponds to our road network, we developed a systematic protocol for acquiring street-level imagery. For the geographic midpoint of each OSM road segment, the Google Street View API was queried in order to retrieve a bi-directional image pair. This pair, intended to simulate the comprehensive field of regard of a driver, consists of:
\begin{enumerate}
    \item \textbf{A forward-facing view}, with the camera heading aligned with the vector direction of the OSM linestring.
    \item \textbf{A rear-facing view}, with the camera heading offset by precisely 180 degrees from the forward-facing view.
\end{enumerate}
A representative example of such an image pair is illustrated in Figure~\ref{fig:svi_frontback}. This bi-directional sampling strategy was deliberately implemented to mitigate the limitations inherent to a single viewpoint, such as the occlusion of salient features. By providing complementary perspectives, this approach enables the LMM to build a more robust contextual understanding of the immediate road environment. To ensure consistency across the dataset, all images were standardised to a resolution of $6656 \times 3328$ pixels with a 90-degree horizontal field of view (HFOV). Table~\ref{tab:study_data} summarises the temporal alignment between Sunbury's crash records and Street View image capture dates.

\begin{table}[htbp]
\centering

\caption{Temporal Coverage of Sunbury Crash Records and Street View Imagery}
\label{tab:study_data}
\resizebox{\linewidth}{!}{%
\begin{tblr}{
  width = \linewidth,
  colspec = {X[l] r},
  rowsep = 0.5pt,
  colsep = 4pt,
  hline{1,Z} = {1pt},
  hline{2} = {0.5pt},
}
\textbf{Timing Metric} & \textbf{Sunbury} \\
Crash record period & Jan 2012--Jan 2024 \\
Image capture period & Jan 2010--Apr 2024 \\
Images in crash period & 97\% \\
Images outside crash period & 3\% \\
Crashes before image capture & 79\% \\
\end{tblr}%
}
\end{table}

\subsubsection{Multi-Modal Prompt Engineering with Gemini Model}
The core of the feature extraction process utilised \textbf{Gemini 2.5 Flash} from Google~\cite{comanici_gemini_2025}. This specific LMM was selected for a strategic combination of its technical capabilities: (1) advanced multi-modal reasoning to synthesise information from dual-view imagery, (2) a large context window and cost-effective architecture to ensure scalability and accommodate future research extensions, and (3) a high degree of reliability in generating structured JSON output for automated data processing.

A detailed feature ontology was designed and implemented as a structured, schema-driven prompt for the Gemini API. This ontology organises the visual analysis into a hierarchical structure, thereby ensuring that all facets of the road environment are considered. The ontology is comprised of two primary modules:

\begin{enumerate}
    \item \textbf{Scene Context Classification:} A set of boolean flags used to establish the fundamental road type (\textit{is\_intersection}, \textit{is\_motorway\_or\_freeway}, \textit{is\_highway}, \textit{is\_local\_road}, \textit{is\_ramp}, \textit{is\_arterial\_road}), together with the discrete through-lane count (\textit{number\_of\_lanes}). This initial classification step allows for a high-level characterisation of the environment.
    \item \textbf{Road Safety Attributes:} A collection of fundamental features assessed for every location, each rated on a consistent 0--100 scale for the purpose of quantitative analysis. This includes critical variables such as \textit{pavement\_marking\_quality\_score},
    \textit{visual\_clarity\_score}, \textit{shoulder\_quality\_score},
    \textit{access\_point\_safety\_score}, \textit{road\_surface\_cond\_score}, \textit{road\_curvature\_score}, \textit{footpath\_quality\_score}, and \textit{crosswalk\_quality\_score}.
\end{enumerate}

To enforce this structure programmatically, the ontology was formally defined using a Pydantic \texttt{BaseModel} in Python, passed via the API \texttt{response\_schema} parameter with \texttt{application/json} output (Appendix~\ref{app:prompt_schema}). This model was then used to automatically generate a JSON schema, which was embedded directly into the prompt text. This schema-driven approach is a critical methodological innovation, as it compels the LMM to return its output in a perfectly structured and machine-readable format.

The 15 analysed variables in Table~\ref{variables_summary_stats} were selected because each (i) represents an established crash-risk mechanism or functional-hierarchy/exposure control in safety manuals and literature, and (ii) is inspectable from static daytime front/rear street-level views without ground traffic sensors. Authored iteratively rather than copied from one audit instrument, they span four domains: hierarchy and capacity proxies (six scene-context flags and \textit{number\_of\_lanes}), surface and delineation (\textit{road\_surface\_condition\_score}, \textit{pavement\_marking\_quality\_score}), alignment, roadside forgiveness, access management, and visual load (\textit{road\_curvature\_score}, \textit{shoulder\_quality\_score}, \textit{access\_point\_safety\_score}, \textit{visual\_clarity\_score}), and vulnerable user provision (\textit{footpath\_quality\_score}, \textit{crosswalk\_quality\_score}). Retrospectively, each field maps to four frameworks: the iRAP Drive-on-the-Left Coding Manual~\cite{irap_irap_2026}, Austroads Guide to Road Safety Part~6 (Appendix~H)~\cite{hillier_guide_2022}, the AASHTO \textit{Highway Safety Manual} (HSM, Parts~C and D, Ch.~10--16)~\cite{aashto_highway_2010}, and FHWA \textit{Road Safety Audit Guidelines} (Ch.~8)~\cite{fhwa_rsa_2006}, plus peer-reviewed studies~\cite{elvik_handbook_2009}. Specifically, \textit{access\_point\_safety\_score} maps to iRAP property access (pp.~82--83), Austroads H.3/H.4 driveway sight distance (pp.~125, 132), HSM Ch.~10, 12, and 13, FHWA~RSA Ch.~8, and driveway-density studies~\cite{gluck_impacts_1999}\cite{hosseinpour_exploring_2014}\cite{haghighi_impact_2018}. The \textit{shoulder\_quality\_score} maps to iRAP paved shoulders (pp.~70--71), Austroads H.3/H.4 shoulder width and edge drop-offs (pp.~126--127, 132), HSM Secs.~13.4--13.5, FHWA~RSA Ch.~8, and shoulder evaluations~\cite{elvik_handbook_2009}\cite{hosseinpour_exploring_2014}\cite{haghighi_impact_2018}. The \textit{road\_curvature\_score} maps to iRAP curvature (pp.~51--53), Austroads H.3/H.7 curves and warning signs (pp.~125--126, 145), HSM Sec.~13.6, FHWA~RSA Ch.~8, and curve risk studies~\cite{elvik_handbook_2009}\cite{banihashemi_effect_2016}\cite{wang_effects_2023}\cite{cafiso_crash_2021}. Finally, \textit{visual\_clarity\_score} (JSON key \texttt{visual\_clearity\_score}) has no single iRAP field, mapping instead to Austroads H.3/H.4/H.7 visibility and sign clutter (pp.~124, 127, 129, 144), FHWA~RSA Ch.~8, and human-factors visual-complexity studies~\cite{edquist_effects_2012}\cite{oviedo-trespalacios_impact_2019}. The remaining surface, delineation, and pedestrian scores align with pavement-condition models~\cite{cafiso_crash_2021}\cite{hussein_effect_2021}, HSM Sec.~13.8 and Elvik et al.~\cite{elvik_handbook_2009}, and HSM Ch.~14 and 16 with pedestrian crossing studies~\cite{zegeer_safety_2005}\cite{quistberg_multilevel_2015}\cite{soilan_safety_2018}. These mappings document retrospective topical alignment rather than formal iRAP Star Ratings, HSM CMFs, or audit scores (Appendix~\ref{app:prompt_schema}, Table~\ref{tab:schema_crosswalk}).

Each continuous score is defined in the schema solely by its 0 and 100 endpoint descriptions (Table~\ref{tab:schema_crosswalk}), with three boundary properties documented explicitly. First, intermediate numerical points (such as 25, 50, or 75) have no prompt-specified rubric wording: they represent uncalibrated LMM interpolations between the 0 and 100 endpoints rather than discrete physical bins, and unit differences are not treated as a calibrated physical scale. Second, the schema has no ``not applicable'' option: every field returns a value on every image pair, so absent infrastructure maps to an endpoint (for example, \textit{crosswalk\_quality\_score} = 0 where no crossing is present, and \textit{access\_point\_safety\_score} = 100 on access-controlled corridors). Third, four scores (\textit{pavement\_marking\_quality\_score}, \textit{footpath\_quality\_score}, \textit{crosswalk\_quality\_score}, and \textit{shoulder\_quality\_score}) combine facility provision and physical condition on a single scale, whereas \textit{visual\_clarity\_score} is a holistic perceptual judgement. Because intermediate values are not anchored to visual rubrics, the scores are evaluated empirically through five-run repeatability (Table~\ref{variables_summary_stats}) and agreement with one annotator on 972 selected pairs (Tables~\ref{tab:human_flash_binary}--\ref{tab:human_flash_numeric}), which shows higher consistency on physical facilities such as pavement markings (ICC 0.81) and footpaths (ICC 0.78) than on perceptual visual clarity (ICC 0.37, extremes in Fig.~\ref{fig:visual_clarity_extremes}) or sparse crossings (ICC 0.10).

This automated process transformed the entire corpus of raw visual data into a structured feature matrix.  An overview of the resulting dataset, including key summary statistics for each extracted feature, is presented in Table~\ref{variables_summary_stats}.

{\subsection{Agreement with One Annotator Across LMMs and Vision Baselines}}

\begin{table}[htbp]
\centering

\caption{Agreement of Zero-Shot Models and Supervised CNN Baselines with One Annotator on 972 Selected Pairs}
\label{tab:human_five_lmm}
\resizebox{\linewidth}{!}{%
\begin{tblr}{
  colspec = {l c c r r},
  rowsep = 0.4pt,
  colsep = 3pt,
  hline{1,Z} = {1pt},
  hline{2} = {0.5pt},
  hline{9} = {0.3pt},
}
\textbf{Model} & \textbf{Mean $\kappa$ [95\% CI]} & \textbf{Mean ICC [95\% CI]} & \textbf{Score MAE} & \textbf{Lane MAE} \\
\SetCell[c=5]{l}\textit{Zero-shot LMMs and vision foundation model (no training labels)} & & & & \\
Gemini 2.5 Flash & 0.50 [0.44, 0.55] & 0.54 [0.52, 0.56] & 11.19 & 0.15 \\
Gemini 3.5 Flash-Lite & 0.42 [0.39, 0.46] & 0.53 [0.51, 0.55] & 9.42 & 0.15 \\
Claude Haiku 5.5 & 0.31 [0.28, 0.34] & 0.53 [0.51, 0.54] & 13.65 & 0.09 \\
DeepSeek-V4.1-Flash & 0.30 [0.27, 0.33] & 0.47 [0.45, 0.49] & 13.04 & 0.13 \\
GPT-6 Luna & 0.52 [0.46, 0.57] & 0.60 [0.58, 0.62] & 10.64 & 0.07 \\
CLIP ViT-L/14~\cite{radford_learning_2021} & 0.32 [0.29, 0.37] & -- & -- & 0.19 \\
\SetCell[c=5]{l}\textit{Supervised CNN baselines (5-fold spatial CV on single-annotator labels)} & & & & \\
ResNet-50 & 0.45 [0.42, 0.48] & 0.60 [0.58, 0.61] & 11.26 & 0.07 \\
VGG16-BN & 0.42 [0.39, 0.45] & 0.59 [0.57, 0.61] & 11.41 & 0.07 \\
YOLO26n-cls & 0.41 [0.38, 0.44] & 0.59 [0.57, 0.61] & 11.34 & 0.07 \\
\end{tblr}%
}
\end{table}

\begin{table}[htbp]
\centering

\caption{Gemini 2.5 Flash Against One Annotator, Binary Fields on 972 Selected Pairs}
\label{tab:human_flash_binary}
\resizebox{\linewidth}{!}{%
\begin{tblr}{
  colspec = {l r r c r r},
  rowsep = 0.4pt,
  colsep = 3pt,
  hline{1,Z} = {1pt},
  hline{2} = {0.5pt},
}
\textbf{Field} & \textbf{Human yes} & \textbf{Exact} & \textbf{$\kappa$ [95\% CI]} & \textbf{Sens.} & \textbf{Spec.} \\
Is intersection & 115 & 0.91 & 0.53 [0.44, 0.62] & 0.50 & 0.97 \\
Is motorway or freeway & 133 & 0.95 & 0.75 [0.68, 0.81] & 0.69 & 0.99 \\
Is highway & 101 & 0.79 & 0.38 [0.32, 0.45] & 0.92 & 0.78 \\
Is ramp & 15 & 0.99 & 0.38 [0.10, 0.63] & 0.27 & 1.00 \\
Is arterial road & 76 & 0.90 & 0.26 [0.16, 0.36] & 0.29 & 0.95 \\
Is local road & 662 & 0.85 & 0.68 [0.63, 0.72] & 0.80 & 0.95 \\
\end{tblr}%
}
\end{table}

\begin{table}[htbp]
\centering

\caption{Gemini 2.5 Flash Against One Annotator, Numeric Fields on 972 Selected Pairs}
\label{tab:human_flash_numeric}
\resizebox{\linewidth}{!}{%
\begin{tblr}{
  colspec = {l c r r r},
  rowsep = 0.4pt,
  colsep = 3pt,
  hline{1,Z} = {1pt},
  hline{2} = {0.5pt},
}
\textbf{Field} & \textbf{ICC [95\% CI]} & \textbf{MAE} & \textbf{Bias} & \textbf{Spearman $\rho$} \\
Number of lanes & 0.46 [0.38, 0.53] & 0.15 & $-$0.03 & 0.47 \\
Visual clarity & 0.37 [0.31, 0.43] & 7.8 & $-$7.1 & 0.54 \\
Shoulder quality & 0.53 [0.48, 0.58] & 18.2 & $-$1.5 & 0.48 \\
Road curvature & 0.49 [0.44, 0.54] & 13.0 & 9.5 & 0.54 \\
Road surface condition & 0.63 [0.57, 0.69] & 4.5 & $-$0.8 & 0.62 \\
Pavement marking & 0.81 [0.78, 0.84] & 13.0 & 0.1 & 0.75 \\
Footpath quality & 0.78 [0.74, 0.82] & 11.8 & $-$0.5 & 0.77 \\
Crosswalk quality & 0.10 [0.02, 0.19] & 10.5 & $-$2.5 & 0.15 \\
Access point safety & 0.66 [0.62, 0.69] & 10.8 & $-$6.6 & 0.78 \\
\end{tblr}%
}
\end{table}

Feature extraction was evaluated as agreement with one annotator on 972 selected bi-directional image pairs (571 Sunbury, 401 Gisborne) across the 15 variables in Table~\ref{variables_summary_stats} (six binary indicators, \textit{number\_of\_lanes}, and eight 0 to 100 scores). Ratings were produced by one author with a professional background in transport and data science from a suburb stratified random sample of Sunbury and Gisborne panoramas. The annotator inspected each paired front and rear rectilinear crop while reading the exact verbatim JSON field definitions supplied to the LMM (Appendix~\ref{app:prompt_schema}, Table~\ref{tab:schema_crosswalk}) and remained completely blind to all LMM predictions and crash data. From 1,626 rated panoramas (1,286 complete across all schema fields and 340 categorical and lane only), 91 were excluded because they had no eligible crop job in the analysed capture manifest and 166 were excluded because the panorama served multiple directional crop jobs (ambiguous viewing direction), leaving 1,369 unambiguous one to one directional pairs. Excluding 232 partial pairs without continuous scores (1,137 complete) and 165 pairs lacking archived responses from at least one of the five LMMs yielded the 972 common model pairs (654 excluded overall). Because ratings come from one author annotator on selected pairs without an independent second rater, these results quantify single annotator agreement and not independent multi expert ground truth or inter rater reliability. Five archived LMMs (Gemini 2.5 Flash pass 1, Gemini 3.5 Flash-Lite, Claude Haiku 5.5, DeepSeek-V4.1-Flash, GPT-6 Luna) and zero-shot CLIP ViT-L/14~\cite{radford_learning_2021} were evaluated without tuning on annotator labels (Table~\ref{tab:human_five_lmm}). Zero-shot binary mean $\kappa$ reached 0.50 [0.44, 0.55] for Gemini 2.5 Flash and 0.52 [0.46, 0.57] for GPT-6 Luna, exceeding zero-shot CLIP ViT-L/14 (0.32 [0.29, 0.37], lane MAE 0.19) and DeepSeek-V4.1-Flash (0.30 [0.27, 0.33]). Numeric mean ICC(2,1) spanned 0.47 [0.45, 0.49] to 0.60 [0.58, 0.62], with Gemini 2.5 Flash at 0.54 [0.52, 0.56] (score MAE 11.19, lane MAE 0.15). Supervised baselines trained on the single annotator labels via five-fold grouped spatial-block CV (777 to 779 training pairs per fold, 40 camera-position blocks) reached binary mean $\kappa$ of 0.41 to 0.45 for CNNs (ResNet-50, VGG16-BN, YOLO26n-cls, with numeric ICC 0.59 to 0.60, score MAE 11.26 to 11.41, and lane MAE 0.07) and matched the leading zero-shot LMMs when trained on frozen CLIP ViT-L/14 (0.51 [0.48, 0.54], lane MAE 0.05) or DINOv2~\cite{oquab_dinov2_2024} (0.50 [0.47, 0.53], lane MAE 0.05) embeddings, so no universal LMM superiority is claimed.

Fieldwise metrics for Gemini 2.5 Flash appear in Tables~\ref{tab:human_flash_binary} and~\ref{tab:human_flash_numeric}. On binary classification, agreement was highest for motorway or freeway ($\kappa = 0.75$ [0.68, 0.81], exact agreement 0.95) and local road ($\kappa = 0.68$ [0.63, 0.72], exact agreement 0.85), moderate for intersection ($\kappa = 0.53$ [0.44, 0.62]), and lower for highway ($\kappa = 0.38$ [0.32, 0.45], sensitivity 0.92, specificity 0.78), rare ramp pairs (15 human positives, $\kappa = 0.38$ [0.10, 0.63], sensitivity 0.27), and arterial road ($\kappa = 0.26$ [0.16, 0.36]). On numeric attributes, ICC(2,1) reached 0.81 [0.78, 0.84] for pavement marking ($\rho = 0.75$) and 0.78 [0.74, 0.82] for footpath quality ($\rho = 0.77$), with moderate agreement for access point safety (0.66 [0.62, 0.69]), road surface condition (0.63 [0.57, 0.69], MAE 4.5), shoulder quality (0.53 [0.48, 0.58], MAE 18.2), road curvature (0.49 [0.44, 0.54], bias $+$9.5), and number of lanes (0.46 [0.38, 0.53], MAE 0.15). Agreement was lower for visual clarity (ICC 0.37 [0.31, 0.43], bias $-$7.1, $\rho = 0.54$) and lowest for crosswalk quality (ICC 0.10 [0.02, 0.19], MAE 10.5, $\rho = 0.15$). Accordingly, these low-ICC variables warrant cautious interpretation in downstream SHAP profiles. Logged 972-pair list-price inference costs per 1,000 image pairs (excluding SVI acquisition and human audit) were USD~6.72 for Gemini 2.5 Flash (Vertex AI Standard, 2,560/2,379 mean input/output tokens), USD~1.28 for Gemini 3.5 Flash-Lite (4,933/435), USD~1.07 for Claude Haiku 5.5 (6,108/923), USD~1.32 for DeepSeek-V4.1-Flash (3,029/344, assumed rate), and USD~0.36 for GPT-6 Luna (Flex, 3,485/735).

\subsection{LMM Output Consistency Validation}

A critical prerequisite for using an LMM as a scientific measurement tool is to establish the reliability and consistency of its outputs. To this end, we conducted a comprehensive validation of the LMM's output stability across the entire dataset. Each of the bi-directional image pairs was processed through the LMM five independent times, yielding five complete feature datasets. This exhaustive and full-dataset approach ensures our validation is robust across the full diversity of road environments in the study area. For all API calls, the model's sampling temperature was set to 0.0 to promote deterministic outputs while preserving the model's nuanced assessment capabilities.

To quantify consistency, the average standard deviation for each feature across the five runs was calculated as a measure of absolute variance. The results, presented in 
Table~\ref{variables_summary_stats}, confirm a high degree of output stability. For key continuous variables rated on a 100-point scale, such as \textit{road\_surface\_condition\_score} and \textit{visual\_clarity\_score}, the average standard deviations were exceptionally low (1.7 and 1.9, respectively), which indicates minimal absolute variation.

More importantly, for all factual boolean classifications (e.g. \textit{is\_intersection}, \textit{is\_highway}), the LMM's output was 100\% deterministic, with a standard deviation of zero across all segments. This perfect stability on categorical tasks is a crucial finding, confirming the model's ability to reliably perform rule-based classification from visual data. Similarly, the discrete \textit{number\_of\_lanes} feature exhibited negligible variance (Std = 0.1), demonstrating high reliability.
This empirical validation provides evidence of strong measurement repeatability across repeated temperature-0.0 calls, though repeatability alone does not establish accuracy against ground truth, which is assessed separately as agreement with one annotator on selected pairs in Section~III-C (Tables~\ref{tab:human_five_lmm}--\ref{tab:human_flash_numeric}).

\subsection{Target Variable Formulation: Crash Cost Scenario}

\begin{table}[htbp]
\centering

\caption{Estimated social cost of road crashes in Australia in 2020}
\label{crash_cost_summary_stats}
\resizebox{\linewidth}{!}{%
\begin{tblr}{
  width = \linewidth,
  rowsep = 0.5pt,
  colspec = {X[l] X[r] X[r]},
  hline{1,Z} = {1pt}, 
  hline{2} = {0.5pt}, 
}
\textbf{Severity} & \textbf{Cost (AUD)} & \textbf{Normalised Ratio} \\
Fatal & \$3,174,687 & 230.07 \\
Hospitalised injury & \$282,446 & 20.47 \\
Non-hospitalised injury & \$30,404 & 2.20 \\
Property damage only & \$13,799 & 1.00 \\
\end{tblr}%
}
\end{table}

To create a target variable that reflects the severity and true societal impact of crashes, we moved beyond raw counts. A simple tally treats a fatal crash and a minor incident as equal, masking the disproportionate cost of severe events. We address this by using a Total Weighted Crash Count (TWCC) (Table~\ref{crash_cost_summary_stats}) for each road segment, which incorporates the official social costs of different crash severities expressed as dimensionless normalised ratios relative to a property-damage-only (PDO) crash.

The weights are based on the valuations for fatal, serious injury, and minor injury crashes published by the Bureau of Infrastructure and Transport Research Economics (BITRE) \cite{steinhauser_social_2022}. The Total Weighted Crash Count (TWCC) for a given segment $s$ is calculated as:

\begin{align}
\text{TWCC}_{s} &= \sum_{i \in \mathcal{C}_s} \left( \text{CrashCount}_i \times \text{SocialCost}_i \right) \label{eq:twcc}
\end{align}

\noindent where:
\begin{itemize}
    \item $\text{TWCC}_{s}$ is the total weighted crash count for segment $s$ (in PDO-equivalent cost units).
    \item $\mathcal{C}_s$ is the set of all crashes $i$ occurring within segment $s$.
    \item $\text{CrashCount}_i$ is the number of crashes of a particular severity type in record $i$.
    \item $\text{SocialCost}_i$ is the corresponding normalised severity-cost ratio (Table~\ref{crash_cost_summary_stats}: 230.07 fatal, 20.47 hospitalised injury, 2.20 non-hospitalised injury, 1.00 PDO), derived from official valuation studies.
\end{itemize}

\begin{figure}[!t]
  \centering
  \includegraphics[width=0.78\columnwidth]{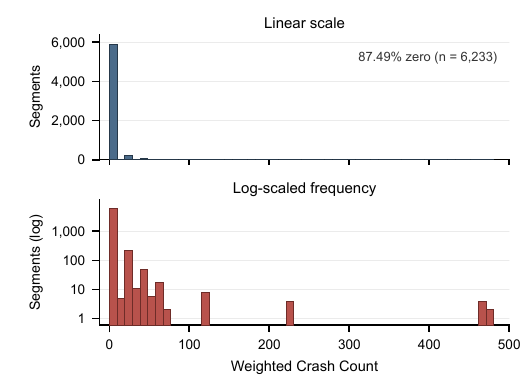}
  \caption{Distribution Plots of Weighted Crash Count}
  \label{fig:distribution_wcc}
\end{figure}

\subsection{Feature Engineering and Transformation}
The continuous variables in our dataset, such as quality scores were hypothesized to have complex, non-linear relationships with crash risk. To capture these dynamics and create more powerful predictors, a systematic process of feature engineering was performed, guided by established road safety principles. This process involved two primary techniques:

\begin{enumerate}
    \item \textbf{Composite Index Creation:} Conceptually related variables were combined into single, meaningful metrics to reduce dimensionality and represent broader safety concepts.
    \item \textbf{Discretisation:} Continuous variables were transformed into discrete categories (e.g. ``Good'', ``Poor'') to help the model to capture threshold effects and to improve interpretability. The binary Good/Poor scheme mirrors the ordinal quality coding (e.g., Good/Poor) used for visually assessed attributes such as pedestrian crossing quality in the internationally validated iRAP protocol \cite{irap_irap_2024}. Consistent with this convention, each relevant score was mapped to a binary category using a single fixed cut-point of 50, which separates predominantly deficient from predominantly adequate conditions.
\end{enumerate}

The following examples illustrate these transformations:

\begin{itemize}
    \item \textbf{Engineered Feature: Pavement Marking (Good/Poor)}
        \begin{itemize}
            \item \textit{Raw Feature:} \textit{pavement\_marking\_score}
            \item \textit{Method:} Discretisation
        \end{itemize}

    \item \textbf{Engineered Feature: Pedestrian Friendliness (Good/Poor)}
        \begin{itemize}
            \item \textit{Raw Features:} \textit{footpath\_quality\_score} and \textit{crosswalk\_quality\_score}
            \item \textit{Methods:} A two-step process involving (1) Composite Index Creation, followed by (2) Discretisation of the resulting index.
        \end{itemize}
\end{itemize}

It is imperative to conceptualise these engineered features as objective measures of the physical, geometric, and environmental state of the road network, distinctly separate from historical crash risk itself. The LMM was prompted exclusively to evaluate the condition of the built environment from static visual snapshots (e.g., the physical deterioration of the pavement, the presence of line markings, or the provision of footpaths). The model remained entirely blind to historical crash records, traffic volumes, and predefined risk metrics. Consequently, the derived variables strictly represent the provision and condition of physical infrastructure rather than acting as latent proxies for crash probability. To avoid cut-point dependence, all reported SHAP plots (Figures~\ref{fig:shap_road_type} and~\ref{shap_dependence_plots}) and binary occurrence models (Table~\ref{tab:external_15vars}) retain the continuous 0 to 100 LMM scores directly without binary discretisation or composite indices.

\subsection{Predictive Modelling and Evaluation}

\begin{figure}[!t]
  \centering
  \includegraphics[width=0.78\columnwidth]{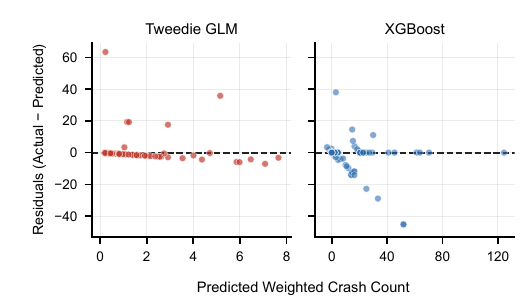}
  \caption{Residual Plots of Tweedie and XGBoost model}
  \label{fig:residual_plot}
\end{figure}

Prior to model implementation, distributional diagnostics were performed on the target variable (Figure~\ref{fig:distribution_wcc}). The analysis revealed extreme zero-inflation, with 87.49\% of the 6,233 road segments recording zero crashes. Furthermore, the data exhibited severe overdispersion (Variance = 308.22, Mean = 2.33, Dispersion Index = 132.02) and an extreme right-skewness of 20.33. Because the target variable is a continuous severity-weighted crash cost measure rather than a discrete count, conventional Poisson and Negative Binomial count regression models were not considered appropriate for this outcome. The analysis instead focuses on evaluating the predictive relevance of the extracted visual features using models suited to the observed outcome. Consequently, non-parametric ensemble tree regressors were selected, as they natively partition zero-inflated data without requiring restrictive distributional assumptions. As predictive modelling here validates feature signal rather than calibrated cost forecasting, TWCC regression (Table~\ref{model_performance_result}) is paired with binary occurrence modelling using nested spatial CV and paired 95\% CIs (Table~\ref{tab:external_15vars}).

To empirically validate the relevance of the LMM-extracted features, a predictive modelling phase was conducted. While SVI inherently lacks dynamic traffic volume data (AADT) and real-time conflict patterns, controlling for traffic exposure is critical to prevent the overestimation of visual feature importance. To address this within the constraints of visual data, the LMM-extracted functional road classifications (e.g. \textit{is\_arterial\_road}, \textit{is\_local\_road}) and structural capacity metrics (\textit{number\_of\_lanes}) were utilised as proxy variables for exposure and operating speed. By predicting historical crash costs using these proxies with and without the qualitative environmental features, the model provides a coarse visual proxy baseline for roadway class and capacity without controlling for measured AADT, operating speed, or conflict opportunity.

A suite of powerful, tree-based ensemble models was used to develop the final crash prediction models: Random Forest, XGBoost, LightGBM, and CatBoost. Spatial validation follows each task. Vision baselines (Table~\ref{tab:human_five_lmm}) used 5-fold grouped spatial-block CV over 40 camera-position blocks (777 to 779 training pairs per fold, inner tuning). Binary occurrence models (Table~\ref{tab:external_15vars}) used 10$\times$5-fold spatial-block CV across 40 $k$-means blocks per area (grouping shared panoramas and crashes), nested 3-fold tuning, and 1,000-draw spatial-block bootstrap 95\% CIs. Sunbury TWCC benchmarks (Table~\ref{model_performance_result}) used spatially stratified group ten-fold cross-validation with fixed hyperparameters and test $R^2$, RMSE, and MAE. To ensure the final model was not a ``black box'', the best-performing model was interpreted using SHAP (SHapley Additive exPlanations). This technique quantifies the magnitude and direction of each feature's contribution to the model's predictions, providing clear, actionable insights into the key environmental correlates of crash risk.

\section{Results and Discussion}

\begin{table}[htbp]
\centering

\caption{Model Performance Table}
\label{model_performance_result}
\resizebox{\linewidth}{!}{%
\begin{tblr}{
  width = \linewidth,
  rowsep = 0.5pt,
  colspec = {X[1.2, l] X[1, c] X[1, c] X[1, c] X[1, c] X[1, c]},
  hline{1,10} = {-}{0.08em}, 
  hline{2} = {-}{},
  hline{6} = {dashed},       
}
\textbf{Metric} & \textbf{Tweedie} & \textbf{Random Forest} & \textbf{XGBoost} & \textbf{LightGBM} & \textbf{CatBoost} \\
\SetCell[c=6]{l} \textbf{Functional Type Variables (only)} & & & & & \\
$R^2$           & 0.02             & 0.50                   & \textbf{0.51}             & \textbf{0.51}              & 0.49              \\
RMSE            & 20.04            & 12.02                  & \textbf{10.07}            & 10.46             & 11.36             \\
MAE             & 4.06             & 2.61                   & \textbf{2.03}             & 3.14              & 3.13              \\
\SetCell[c=6]{l} \textbf{All Predictors}        & & & & & \\
$R^2$           & 0.03             & 0.68                   & \textbf{0.72}             & 0.64              & 0.63              \\
RMSE            & 19.97            & 9.41                   & \textbf{5.87}             & 8.39              & 8.82              \\
MAE             & 3.95             & 1.14                   & \textbf{0.64}             & 1.26              & 1.05           
\end{tblr}
}
\end{table}

To develop a robust crash prediction model from the LMM-extracted features, a suite of tree-based ensemble models was implemented: Random Forest, XGBoost, LightGBM, and CatBoost. The performance of each model was rigorously evaluated using spatially stratified group ten-fold cross-validation, with the R-squared ($R^2$), Root Mean Squared Error (RMSE) and Mean Absolute Error (MAE) metrics used to quantify predictive accuracy.

Moreover, to justify the use of non-parametric ensembles over the SPFs that dominate the crash prediction literature, a traditional statistical baseline was established. Because the target variable is continuous, strongly right-skewed and zero-inflated, we adopted a Tweedie Generalised Linear Model (GLM), which is a compound Poisson-gamma formulation that generalises the Poisson and Negative Binomial families and is well suited to this distributional regime. As reported in Table~\ref{model_performance_result}, the rigid parametric structure of the Tweedie GLM was unable to capture the highly non-linear variance of the visual features, returning near-zero $R^2$ values and large absolute errors. Within this TWCC benchmark, non-parametric tree ensembles fit the non-linear visual feature relationships better than the parametric Tweedie GLM.
 
Furthermore, a ``Proxy-Only'' baseline was developed restricted to basic structural descriptors, including the road-classification indicators and the number of lanes. In Table~\ref{model_performance_result}, this proxy baseline reaches an $R^2$ of 0.51 (XGBoost), indicating that coarse road typology captures part of the variation linked to traffic exposure. Adding the qualitative LMM variables (such as pavement condition, visual clarity, and access point safety) raises XGBoost $R^2$ from 0.51 to 0.72 and lowers MAE from 2.03 to 0.64 on this split, showing added predictive signal beyond coarse road class and lane count even though measured traffic exposure remains absent.

We validate the regression formulation by comparing its residuals to those of a traditional GLM (Figure~\ref{fig:residual_plot}). The Tweedie GLM is structurally limited, as it compresses predictions and systematically fails to capture the extreme right tail of high-severity crashes. In contrast, the ensemble tree formulation effectively models these critical outliers, explaining significantly more variance and yielding a higher $R^2$ value. Despite local overpredictions on zero-crash segments, the ability to identify extreme risks justifies the use of ensemble trees over traditional GLMs for feature-signal validation, though zero-inflated TWCC $R^2$ is tail-sensitive and uncalibrated (Section~\ref{subsec:portability} separately tests binary occurrence AUC with paired 95\% CIs and prevalence calibration).

\begin{figure*}[!t]
  \centering
  \includegraphics[width=0.86\textwidth]{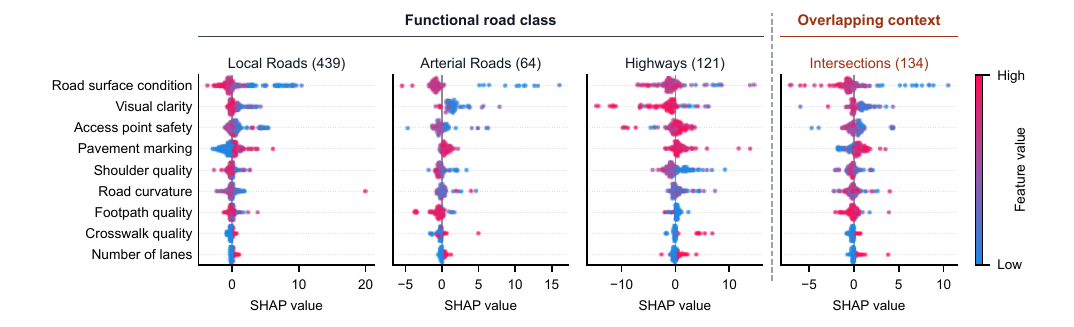}
  \caption{SHAP summary across functional road classes and the overlapping intersection context}
  \label{fig:shap_road_type}
\end{figure*}

To extract actionable road safety insights, we employed SHapley Additive exPlanations (SHAP) \cite{lundberg_unified_2017}. The SHAP summary plot presented in Figure~\ref{fig:shap_road_type} provides a comprehensive overview of feature importance and the nature of the impact of each feature on the output of the model. Features are ranked vertically by their mean absolute SHAP value, signifying their overall predictive power. Each point on the plot represents a single road segment. Its colour indicates the value of the feature (red for high, blue for low), and its horizontal position shows its contribution to the final prediction. Positive SHAP values indicate a contribution towards a higher predicted weighted crash count (i.e., greater crash severity), whereas negative values indicate a contribution towards a lower weighted crash count. Throughout this analysis, SHAP values decompose in model predictive associations and do not estimate causal treatment effects, intervention benefits, or engineering thresholds. Road attributes proxy unmeasured traffic exposure, and 79\% of Sunbury crashes precede image capture (Table~\ref{tab:study_data}). Because later imagery can show roads modified after those crashes occurred, the direction of any association cannot be established from these static views.

While crash risk factors can be studied across the entire network, their relative importance is rarely uniform. Empirical evidence indicates that the mechanisms of risk vary substantially with the functional classification of a road, reflecting differences in geometry, usage patterns, and maintenance standards. To capture these nuances, SHAP values from the same fitted model were grouped by functional road class (Local, Arterial, Highways) alongside an overlapping intersection context (\textit{is\_intersection} $= 1$, Fig.~\ref{fig:shap_road_type}), since intersections occur across all road classes rather than forming a separate class.

\subsubsection{\textbf{Local Roads (n=439)}}
Within the fitted model, the Local Roads subset ($n = 439$, the largest group in the holdout split) shows larger SHAP magnitudes for surface condition and access point ratings than for alignment or shoulder variables.

The most influential feature by a considerable margin is the \textit{road\_surface\_condition\_score}. The plot illustrates a powerful and intuitive inverse relationship in which low scores, indicative of poor pavement quality such as cracking, potholes or rutting (blue points) are associated with the largest positive SHAP values and thus are associated with higher predicted weighted crash counts. Conversely, high scores representing well-maintained surfaces consistently produce negative SHAP values, showing the strongest negative predictive association. This finding suggests that pavement condition is the leading predictive correlate of crash risk on local roads. One plausible explanation is that local roads are more prone to progressive surface degradation that is not identified or remediated as promptly as on higher-order roads, allowing defects such as cracking, potholes and rutting to persist. The prominence of this feature therefore flags pavement condition as a priority candidate for local road safety inspection.

Ranking second in importance is the \textit{access\_point\_safety\_score}. Local road networks are inherently characterised by a high density of direct property frontages, resulting in frequent driveways and minor entrances. Within the fitted model, lower access point safety scores are associated with higher predicted crash cost. One plausible mechanism is that frequent driveways and minor entrances with limited sight lines create low speed turning conflicts along residential frontages. These frequent and low-speed conflict points for vehicles entering and exiting the traffic stream are a defining feature of the local road environment, distinguishing them from the highly controlled-access nature of highways.

Further down the hierarchy, \textit{visual\_clarity\_score} remains influential. On local roads, this is less about long-distance sightlines for high-speed reaction and more about immediate hazard perception, which can be obscured by overgrown vegetation, parked vehicles or buildings constructed close to the property line. In addition, \textit{pavement\_marking\_quality\_score} ranks third in mean absolute SHAP impact on local roads (0.71). Higher scores (red points) are associated with positive SHAP values (mean +0.70 for scores $\ge 50$ versus $-$0.64 below 50), which may reflect higher traffic exposure on marked local collector roads than on unmarked residential streets.

Notably, features that are paramount on higher-order roads, such as \textit{road\_curvature\_score} and \textit{shoulder\_quality\_score}, exhibit a much-reduced impact here. The lower operating speeds on local roads mean that curves are more easily negotiated, and the consequences of a run-off-road event are typically less severe, diminishing the relative importance of a forgiving roadside. Within the fitted model, alignment and shoulder variables carry smaller attributions on local streets, where lower operating speeds may limit run off road severity.

\subsubsection{\textbf{Arterial Roads (n=64)}}
The disaggregated SHAP profile for Arterial Roads sits between local streets and highways. Arterial roads function as critical conduits, collecting traffic from local networks and distributing it to major highways, often traversing complex urban and suburban landscapes.

Consistent with the findings for local roads, \textit{road\_surface\_condition\_score} emerges as the most influential predictor. The plot clearly shows that poor surface quality (low scores, blue points) substantially increases the predicted weighted crash count, while well-maintained surfaces show lower predicted crash weights. The continued primacy of this feature on arterial roads is significant. Unlike on low-speed local streets, poor pavement on arterial roads which operate at moderate speeds (e.g., 60--80 km/h), can critically compromise braking performance, especially in the stop-start conditions often found approaching signalised intersections or in congested traffic. Increased stopping distances or unexpected vehicle behaviour on a poor surface in a dense traffic stream is consistent with elevated rear-end and side-swipe crash risk.

However, the analysis reveals the rising importance of \textit{visual\_clarity\_score}, which ranks as the second most impactful feature. This marks a distinct shift from the local road profile and signals a move towards the risk characteristics of highways. On arterial roads, the traffic environment becomes significantly more complex: traffic volumes are higher, the number of lanes is greater, and the mix of road users often includes a greater proportion of pedestrians and cyclists. In this context, a driver's cognitive load increases substantially. Within the fitted model, lower visual clarity scores on arterials are associated with higher predicted crash cost. One plausible explanation is that higher traffic volumes, wider cross sections, and mixed road users make clear sightlines to junctions and crossings more relevant on arterial corridors.

Complementing these primary factors are variables related to the specific conflicts inherent to arterial corridors. Lower \textit{access\_point\_safety\_score} values also associate with higher predicted crash cost on arterial corridors. While access may be more controlled than on local roads, conflicts with vehicles entering or exiting commercial properties at moderate speeds are more severe. In addition, \textit{footpath\_quality\_score} shows a negative predictive association in the model (high score, red points, mean SHAP $-$0.77 for scores $\ge 50$ versus +0.48 below 50), while \textit{crosswalk\_quality\_score} (low single annotator agreement, ICC 0.10, Table~\ref{tab:human_flash_numeric}) has a smaller secondary attribution. One possible explanation is that many arterials carry both through traffic and pedestrian activity, so continuous footpaths coincide with lower predicted crash cost in the model.

\subsubsection{\textbf{Highways (n=121)}}
The SHAP analysis for the Highways subset, which encompasses motorways and other major high-speed routes, shows a distinct shift in the predictive correlates of crash cost. This operational environment characterised by high design speeds (typically 100 km/h), restricted access and a focus on long-distance mobility fundamentally alters the safety-critical tasks for a driver.

\begin{figure}[htbp]
  \centering
  \includegraphics[width=0.55\linewidth]{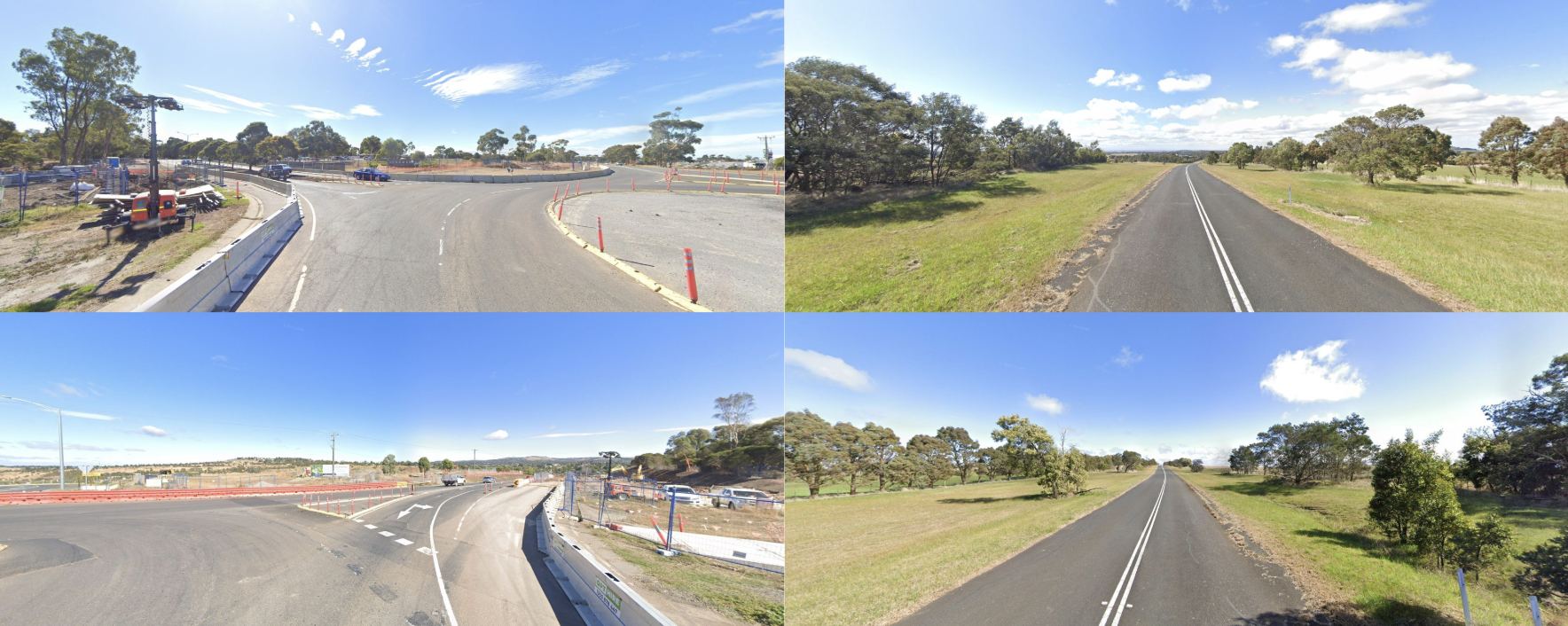}
  \caption{Examples of extreme cases in the \textit{visual\_clarity\_score}. The left panels show front and back views of a roadway segment with low clarity (score = 20), where road works, obstructions and poor delineation reduce visibility. The right panels illustrate a roadway segment with high clarity (score = 100), characterised by unobstructed sight lines, clear markings and minimal roadside distractions.}
  \label{fig:visual_clarity_extremes}
\end{figure}

Within the fitted model, \textit{visual\_clarity\_score} carries the largest predictive attribution on highways. Low scores associate with the highest positive SHAP values, and high scores correspond to the largest negative contributions.  This contrast appears in Figure~\ref{fig:visual_clarity_extremes}, which compares a low clarity segment (score 20) against a high clarity segment (score 100). One plausible human factors explanation is that visual clutter and restricted sightlines compress available reaction time at highway speeds, although these observational SHAP values do not establish a causal intervention effect.

Following visual clarity, the analysis highlights the importance of forgiving design principles, a cornerstone of the Safe System approach. \textit{shoulder\_quality\_score} ranks far higher in importance here than for any other road type. On a high-speed motorway, a momentary lapse in attention or a minor driver error can quickly lead to a lane departure. The presence of a wide, sealed, and traversable shoulder (a high score, red points) aligns with forgiving-roadside principles associated with lower run-off-road severity. Conversely, lower shoulder scores (blue points) associate with higher predicted crash cost in the fitted model. One plausible mechanism is that narrow or unsealed shoulders leave less recovery space during high speed lane departures.

While secondary to perceptual and forgiving design features, \textit{road\_surface\_condition\_score} remains a significant factor. On a highway, the kinetic energy of vehicles is immense. A high-quality road surface is essential for maintaining tyre adhesion, especially during emergency braking or in wet weather. A defect that might be trivial at 60 km/h can be sufficient to initiate a loss of control at 100 km/h. Similarly, \textit{access\_point\_safety\_score} remains influential, reflecting the fact that the most hazardous locations on an otherwise limited-access highway are its interchanges. The safety of merge/diverge areas, determined by the length and geometry of on- and off-ramps, is a critical control point for risk.

\begin{figure*}[!t]
  \centering
  
  \includegraphics[width=0.83\textwidth]{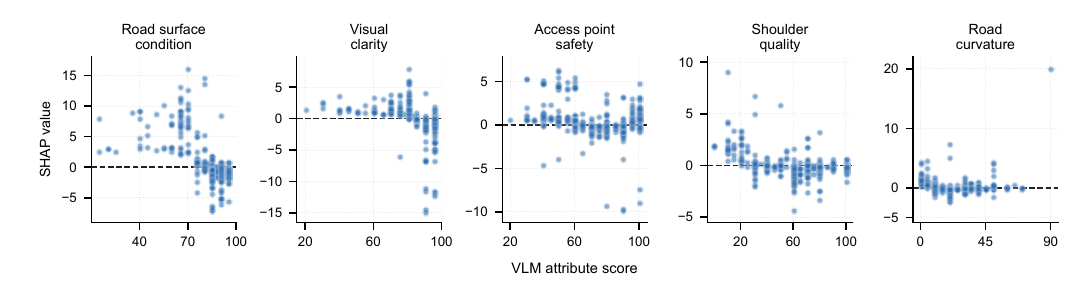}
  \caption{SHAP Dependence Plots}
  \label{shap_dependence_plots}
\end{figure*}

\subsubsection{\textbf{Intersections (Overlap, n=134)}}
Pooling all 134 held out intersections across local (95), arterial (29), and highway (11, with one dual flagged segment) isolates predictive patterns at junction zones. Within the fitted model, lower \textit{road\_surface\_condition\_score} values at intersections carry the largest positive attributions and are associated with higher predicted crash cost. One plausible mechanism is that braking, accelerating, and turning at junctions place high demand on tyre pavement friction, so polished aggregate, potholes, or rutting may elevate loss of control or rear end collision risk.

Second in mean absolute attribution is \textit{visual\_clarity\_score}, where medium to low scores associate with higher predicted crash cost in the fitted model. One plausible explanation is that obstructed sight triangles, dense signage, or complex layouts raise cognitive load when drivers judge gaps and check for conflicting traffic or pedestrians at junctions.

Lower \textit{access\_point\_safety\_score} values also correspond to higher predicted crash cost at junctions in the fitted model. One possible explanation is that low ratings capture unmanaged multi leg junctions or skewed approaches where turning conflicts are more complex than at signalised intersections or roundabouts.

\subsection{Attribution Magnitudes and Feature Interactions}

While the SHAP summary plots establish the hierarchy of feature importance, they do not show how in-model attributions vary across a feature's range or reveal how features interact within the predictive model. To address this, we employed SHAP dependence plots (Figure~\ref{shap_dependence_plots}), which display each feature's conditional contribution to the model's prediction across its continuous score range.

\subsubsection{Non-Linear Predictive Associations}
The dependence plots show non-linear model attributions with wide vertical scatter across the score range. For \textit{road\_surface\_condition\_score}, fitted attributions follow a gradual shift with substantial scatter around a score of 75. All 67 held out segments scored below 75 carry positive SHAP values (ranging from +2.06 to +16.01, median +6.88), whereas the 39 segments scored exactly 75 drop to a median of +0.75 (ranging from $-$3.95 to +5.74) and pull the combined median for scores of 75 or less ($n = 106$) down to +3.18. Above 75 ($n = 518$), attributions are mostly negative (median $-$0.48, reaching $-$7.07), though 71 segments remain positive (including 29 of 49 segments at score 80, median +0.11). Because these values describe observational patterns in a fitted model over uncalibrated 0 to 100 scores, the decline near 75 reflects an empirical model trend and not a causal engineering threshold or measured maintenance benefit.

\subsubsection{Conditional Interactions via SHAP Dispersion}
Furthermore, the plots illustrate conditional feature interactions. In a SHAP dependence plot, vertical dispersion of SHAP values at a specific feature value indicates that the model is capturing interaction effects with other variables. The same feature value yields different predicted contributions depending on the surrounding context.

This interaction is highly pronounced in the Visual Clarity Score and Access Point Safety Score. For instance, at a high visual clarity score of 80 to 90, the SHAP values exhibit wide vertical dispersion, with the 5th to 95th percentile spanning $-$1.59 to +1.62 and extreme segments ranging from $-$14.68 to +7.86. This variance demonstrates that visual clarity does not operate in a vacuum. Within the fitted model, high clarity scores associate with lower predicted crash cost in some contexts and higher cost in others depending on accompanying road features, showing no uniform safety effect.

\subsection{Cross-Region Transferability}
\label{subsec:portability}

\begin{figure*}[!t]
  \centering
  \includegraphics[width=0.91\textwidth]{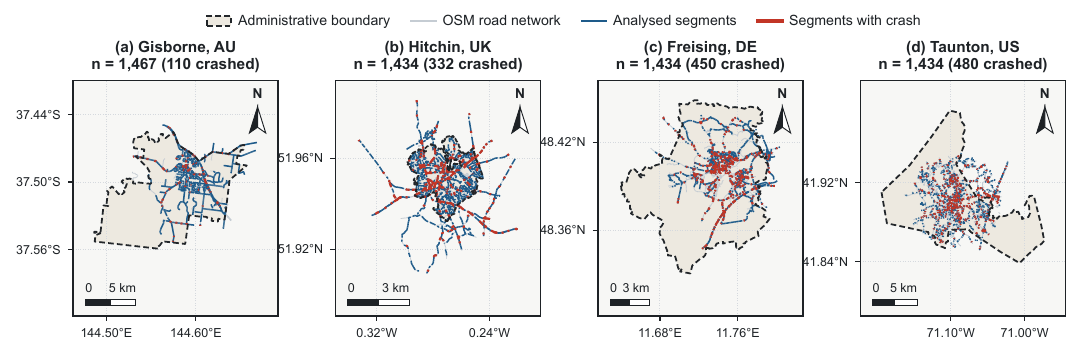}
  \caption{Study-area maps for replication and external-transfer sites (WGS~84, with coordinates, north arrows, scale bars, official administrative boundaries, OSM roads, analysed segments, and crash segments): (a)~Gisborne, AU (ABS SAL 2021, Victorian Road Crash Data 2012--2024), (b)~Hitchin, UK (ONS BUA 2022, DfT STATS19 2012--2023), (c)~Freising, DE (OSM municipal boundary, Unfallatlas 2016--2025), and (d)~Taunton, US (OSM municipal boundary, MassDOT 2012--2020).}
  \label{fig:gisborne}
\end{figure*}

\begin{table}[htbp]
\centering

\caption{Predictive performance of the XGBoost model in the Gisborne region.}
\label{tab:gisborne_result}
\resizebox{\linewidth}{!}{%
\begin{tblr}{
  width = \linewidth,
  colspec = {X[c]X[c]X[c]X[c]},
  cells = {c},
  cell{1}{2} = {c=3}{c}, 
  hline{1,4} = {-}{0.08em}, 
  hline{2} = {2-4}{},       
  hline{3} = {-}{},         
}
               & \textbf{Metric Scores}        &               &              \\
\textbf{Model} & \textbf{R\textsuperscript{2}} & \textbf{RMSE} & \textbf{MAE} \\
XGBoost        & 0.70                        & 6.24        & 0.56       
\end{tblr}
}
\end{table}

Because the feature-extraction process requires no region-specific
training, the framework can in principle be applied to a new
environment without redevelopment. To test this, we re-fit the entire
pipeline in a second, independent suburban context in Gisborne, Victoria (Figure~\ref{fig:gisborne}a),
applying the identical image-acquisition protocol, prompt ontology, and
modelling procedure used for Sunbury.

We re-fit the prediction model on Gisborne data rather than transferring the Sunbury-trained model directly, so the test
evaluates the portability of the \emph{feature-extraction methodology},
not the generalisability of a single trained model. As reported in
Table~\ref{tab:gisborne_result}, the re-fitted XGBoost model achieved
$R^2 = 0.70$ (RMSE $= 6.24$, MAE $= 0.56$), closely matching the primary
case study ($R^2 = 0.72$). This consistency across two independent regions provides initial evidence that the LMM-based extraction methodology transfers without modification. In Gisborne, 2012--2024 crashes also preceded predominantly recent Street View imagery (median capture year 2025, with 7\% within the crash period and 99\% of segment-crash records before image capture).

\begin{table}[htbp]
\centering

\caption{External-Country Tests of Occurrence AUC Using the 15 Variables (Extractor: Gemini 3.5 Flash-Lite)}
\label{tab:external_15vars}
\resizebox{\linewidth}{!}{%
\begin{tblr}{
  colspec = {l l r r c},
  rowsep = 0.4pt,
  colsep = 2pt,
  hline{1,Z} = {1pt},
  hline{2} = {0.5pt},
  row{4} = {abovesep=1.2pt},
  row{6} = {abovesep=1.2pt},
  row{8} = {abovesep=1.2pt},
  row{10} = {abovesep=1.2pt},
  row{12} = {abovesep=1.2pt},
  row{14} = {abovesep=1.2pt},
}
\textbf{Fitted and evaluated} & \textbf{Learner} & \textbf{Func. type} & \textbf{All 15} & \textbf{Gain [95\% CI]} \\
Sunbury \& Gisborne (Australia) & Logistic & 0.645 & 0.707 & 0.061 [0.037, 0.087] \\
 & XGBoost & 0.646 & 0.714 & 0.068 [0.044, 0.093] \\
Hitchin (UK) & Logistic & 0.603 & 0.759 & 0.156 [0.104, 0.210] \\
 & XGBoost & 0.601 & 0.754 & 0.153 [0.103, 0.205] \\
Australia $\rightarrow$ Hitchin (UK) & Logistic & 0.625 & 0.766 & 0.140 [0.096, 0.182] \\
 & XGBoost & 0.625 & 0.719 & 0.094 [0.050, 0.138] \\
Freising (Germany) & Logistic & 0.551 & 0.720 & 0.170 [0.111, 0.228] \\
 & XGBoost & 0.549 & 0.715 & 0.166 [0.109, 0.220] \\
Australia $\rightarrow$ Freising (Germany) & Logistic & 0.577 & 0.695 & 0.118 [0.087, 0.150] \\
 & XGBoost & 0.578 & 0.685 & 0.107 [0.077, 0.137] \\
Taunton (US) & Logistic & 0.548 & 0.780 & 0.233 [0.194, 0.269] \\
 & XGBoost & 0.549 & 0.781 & 0.232 [0.194, 0.270] \\
Australia $\rightarrow$ Taunton (US) & Logistic & 0.585 & 0.753 & 0.168 [0.135, 0.202] \\
 & XGBoost & 0.585 & 0.723 & 0.137 [0.106, 0.167] \\
\end{tblr}%
}
{\par\vspace{2pt}\footnotesize\raggedright \textit{Note:} Australia denotes the pooled Sunbury and Gisborne sample (3,938 segments), and all 15 variables and road functional type (7 variables) come from Gemini 3.5 Flash-Lite.\par}
\end{table}

To test within-town portability and direct out-of-country transfer without local refitting, we evaluated binary injury-crash occurrence AUC in three commuter towns shown in Figure~\ref{fig:gisborne}b to d. These are Hitchin (UK, 1,434 segments, 332 crashed, DfT STATS19 2012 to 2023, \url{https://data.dft.gov.uk/road-accidents-safety-data/}, left-hand traffic), Freising (Germany, 1,434 segments, 450 crashed, Unfallatlas 2016 to 2025, \url{https://www.opengeodata.nrw.de/produkte/transport_verkehr/unfallatlas/}), and Taunton (US, 1,434 segments, 480 crashed, MassDOT 2012 to 2020, \url{https://geo-massdot.opendata.arcgis.com}, including possible injuries). Each external town was capped at 1,434 segments (2,868 Street View Static API views) under a pre-set imagery and extraction budget. Selection was random with fixed seed 20261024 and did not depend on crash status. Hitchin drew 1,434 segments uniformly at random from 1,841 panorama-covered segments, whereas Freising (1,434 of 2,045) and Taunton (1,434 of 3,555) sampled at random within mapped OSM road classes to match the Melbourne class mix (952 local, 306 arterial, 176 highway). Following the retirement of Gemini 2.5 Flash, Sunbury and Gisborne (3,938 segments, 379 crashed, split 2,471 and 1,467) and all three towns were scored with Gemini 3.5 Flash-Lite under the same 15 variable schema in Table~\ref{variables_summary_stats}, comparing seven road-type and lane predictors against all 15 predictors. Within-region logistic and XGBoost models used 10 repeats of 5-fold spatial-block CV (40 $k$-means blocks, nested 3-fold tuning), whereas direct-transfer models were fitted on Sunbury and Gisborne and applied unchanged, with 95\% CIs from 1,000-draw paired spatial-block bootstraps (up to 100 blocks, seed 12345).

In Table~\ref{tab:external_15vars}, the 15 predictors improved Sunbury and Gisborne occurrence AUC from 0.645 to 0.707 (gain 0.061 [0.037, 0.087], logistic) and 0.646 to 0.714 (0.068 [0.044, 0.093], XGBoost). Within the three towns, all 15 predictors raised AUC to 0.759 and 0.754 (Hitchin), 0.720 and 0.715 (Freising), and 0.780 and 0.781 (Taunton, with gains 0.153 [0.103, 0.205] to 0.233 [0.194, 0.269]). Direct Australia-fitted models also outperformed road functional type in every town (AUC 0.766 and 0.719 in Hitchin, 0.695 and 0.685 in Freising, and 0.753 and 0.723 in Taunton, with gains of 0.094 [0.050, 0.138] to 0.168 [0.135, 0.202], all CIs above zero). Because segment sampling did not condition on crash history, the higher observed crash prevalence in Hitchin (23.2\%), Freising (31.4\%), and Taunton (33.5\%) relative to Sunbury and Gisborne (9.6\%) reflects regional traffic mix, study window length, and injury reporting scope rather than outcome-biased selection. Transferred Australian models therefore under-predicted observed town prevalence (mean predicted 0.106 and 0.112 versus 0.232 in Hitchin, 0.104 and 0.099 versus 0.314 in Freising, and 0.111 and 0.097 versus 0.335 in Taunton, or 29\% to 48\% of observed rates) and require local calibration.

Each external test is retrospective and covers one town, so the strongest claim supported by Table~\ref{tab:external_15vars} is improved retrospective risk ranking in these three town samples. On Static API views (instead of panorama crops), Gemini 3.5 Flash-Lite labelled 76\% to 88\% of segments as local roads (76\% Freising, 84\% Taunton, 88\% Hitchin), which weakened the road-type baseline (within-town AUC 0.548 to 0.603) and enlarged gains. Injury reporting thresholds differ across countries, and most images postdate crashes in Hitchin (91\%) and Taunton (88\%), compared with 99.8\% in-period imagery in Freising.

\section{Discussion}
This study developed and evaluated a framework for extracting structured road environment attributes from street level imagery using zero-shot LMMs and testing those attributes against two historical crash outcomes. The empirical results and scope boundaries are discussed below.

\subsection{Theoretical and Methodological Implications}

Three main findings follow from the evaluation. First, pairing bi-directional street view images with a schema driven prompt yielded stable zero-shot extractions across repeated temperature 0.0 runs and moderate to strong single annotator agreement on observable facilities such as pavement markings (ICC 0.81) and footpaths (ICC 0.78), though perceptual visual clarity (ICC 0.37) and sparse crossings (ICC 0.10) showed much weaker concordance.

Second, adding the qualitative visual variables improved predictive fit over road functional class and lane count alone on both severity weighted crash cost (XGBoost test $R^2 = 0.72$ in Sunbury and replication $R^2 = 0.70$ in Gisborne) and binary injury crash occurrence across Sunbury, Gisborne, and three external town samples (Table~\ref{tab:external_15vars}). Because 79\% of Sunbury crashes precede image capture and measured traffic exposure is unavailable, static street view features do not capture all crash determinants, yet they carry measurable retrospective ranking signal beyond coarse visual road class.

Third, the SHAP analysis showed distinct predictive association profiles across road classes, with surface condition and access point scores carrying the largest attributions on local roads while visual clarity led on highways. These attribution patterns describe how the fitted tree model weights visual features across road types without claiming causal mechanisms, intervention benefits, or universal engineering priorities.

Methodologically, this work signals a departure from the rigid, closed-vocabulary systems of traditional CV. The flexibility of natural language prompting allows for the extraction of a virtually limitless range of safety indicators, from pavement condition to subjective assessments like ``intersection complexity'', without the need for model retraining. This democratises the process of large-scale visual data analysis and opens new avenues for exploring complex, context-dependent safety questions.

\subsection{Practical Implications for Road Safety Management}
The practical implications of this research are significant and far-reaching. For transport authorities and local councils, this framework offers a scalable pathway to conduct network-wide safety audits that are both broad and semantically deep. It enables agencies to move beyond hotspot-based reaction to a system of proactive hazard identification, allowing for more targeted and data-driven infrastructure investment. The methodology is particularly valuable for augmenting or creating foundational road asset datasets, which are often incomplete, outdated, or non-existent, especially in data-poor jurisdictions. 

\subsection{Limitations and Future Work}
While the findings are promising, it is crucial to acknowledge the
study's limitations, which in turn illuminate a clear agenda for future
work. This study was conducted primarily within a single Australian
suburban context. Although the cross-region portability test reported in
Section~\ref{subsec:portability} provides initial evidence that the
feature-extraction methodology transfers without modification, validation
across more diverse geographic, socio-economic, and road-network settings
remains necessary to establish generalisability. Future research should
therefore aim to expand this framework to a wider range of environments,
while treating the trained prediction model itself as context-specific.

Fortunately, the use of an LMM inherently enhances the generalisability of this framework across diverse geographic regions with varying road design standards and visual characteristics. Traditional computer vision models are highly susceptible to domain shift, as a model trained to identify Australian infrastructure will typically fail in regions with different signage conventions or lane marking colours without extensive and costly retraining. In contrast, LMMs leverage internet-scale pre-training, granting them a robust, zero-shot semantic understanding of road environments globally. An LMM can conceptualise ``poor visual clarity'' or ``pavement degradation'' regardless of whether the visual context is a tropical rural road or a snow-covered urban grid. Crucially, when transferring this framework to jurisdictions with different engineering standards, adaptation is achieved entirely through prompt engineering. If a local authority possesses specific criteria for asset compliance, the natural language prompt ontology can be seamlessly updated to reflect these local definitions, obviating the need for model retraining. For highly idiosyncratic visual environments, this approach also supports few-shot prompting, allowing practitioners to calibrate the LMM by simply embedding a small number of local reference images into the query.

Furthermore, our analysis was cross-sectional. A particularly promising avenue for future research lies in incorporating temporal analysis by leveraging historical street-level imagery. This would allow for the study of how environmental changes such as infrastructure upgrades, vegetation growth, or asset degradation affect safety outcomes over time. Moreover, reliance on SVI introduces inherent temporal limitations. There is an inevitable latency between historical crash events (spanning 2012--2024) and the SVI capture dates. While macro-level geometric features and functional road classifications remain highly stable, transient factors such as exact pavement wear may have changed. Because the modelling in this study was designed strictly to validate the extracted static features using proxy variables for traffic volume, dynamic real-time variables were absent.  Because 79\% of Sunbury crashes and 99\% of Gisborne crashes precede image capture, later Street View photographs can show roads that were upgraded, resurfaced, or modified after those crashes occurred, so the direction of any association cannot be established from static cross sectional imagery. A highly promising avenue for future research lies in fusing these LMM-derived infrastructural features with exact dynamic traffic sensor data (AADT) and telematics to transition from infrastructure assessment to holistic spatiotemporal crash prediction. Furthermore, future iterations of this framework could overcome the static nature and update latency of commercial street-level imagery by incorporating crowdsourced data. Leveraging images captured by citizens or vehicle fleets would offer a more dynamic, near-real-time view of the road network, enabling the detection of transient hazards and rapid changes in asset condition.

Beyond these extensions, an area for future work and a prerequisite for responsible deployment is the thorough investigation of potential biases inherent in this LMM-based framework. These biases can manifest at multiple levels. At the model level, the LMM’s vast training corpus may contain geographic or cultural skews, potentially leading it to misinterpret road designs or signage uncommon in its training data. At the data level, the street-level imagery itself may carry sampling bias, because it is captured predominantly during daytime, in fair weather, and often with clear road conditions, thereby systematically overlooking hazards unique to night-time, inclement weather, or different seasons. Finally, the subjective nature of some queries could introduce interpretation bias, where the model’s understanding of a concept may not align with established engineering principles or the lived experiences of diverse road users. Because the schema anchored only the 0 and 100 endpoints, intermediate values cannot be treated as calibrated engineering thresholds, and future deployments should add mid scale rubrics supported by multi rater expert calibration and reference scenes. Therefore, dedicated research is necessary to identify, quantify, and develop mitigation strategies for these biases to ensure the framework's equitable and reliable application across all communities.

Finally, while the visual features proved highly predictive, certain structural variables (such as lane counts and road typologies) inherently act, in part, as visual proxies for unobserved macroscopic variables like traffic volumes (e.g. AADT) and total exposures to risk. While this proxy capability is a significant strength in data-scarce environments where AADT is unavailable, integrating these visual roadway geometry and conditions variables directly with traffic demand data could yield even more comprehensive predictive models. Because road class and lane count do not control for measured AADT, speed, or conflict opportunity, absent exposure data and uncalibrated zero-inflated TWCC regression (versus formal hurdle or Tweedie-boosting models) remain key validation limitations.

\section{Conclusion}
This study evaluated an automated zero-shot LMM workflow for extracting 15 road environment attributes from street level imagery and validating those attributes against two historical crash outcomes, namely severity weighted crash cost and binary injury crash occurrence. Across Australian suburban roads and three external town samples in the UK, Germany, and the US, the extracted visual scores improved retrospective crash occurrence ranking over road functional type and lane count, while transferred probability estimates required local prevalence calibration. Remaining validation boundaries include single annotator benchmarking on selected pairs, post crash imagery timing in several cohorts, and the absence of measured traffic exposure data, so future deployment should combine visual extraction with multi rater expert calibration, mid scale rubrics, and measured traffic volumes.

{
\appendices
\section{Extraction Prompt, JSON Schema, and Crosswalk}
\label{app:prompt_schema}
}

\begin{table*}[!t]
\centering

\caption{JSON Response Schema, Verbatim Definitions, Retrospective Standards Crosswalk, and Safety Rationale for the 15 Analysed Variables}
\label{tab:schema_crosswalk}
\scriptsize
\begin{tblr}{
  width = \textwidth,
  colspec = {X[1.15,l] X[2.35,l] X[1.75,l] X[1.55,l]},
  rowsep = 0.8pt,
  colsep = 2.5pt,
  hline{1,Z} = {1pt},
  hline{2} = {0.5pt},
}
\textbf{JSON Field (Type / Range)} & \textbf{Verbatim Description Sent to Model} & \textbf{Auditing \& Rating Standards} & \textbf{Safety Rationale \& Literature} \\
\texttt{is\_\allowbreak intersection} (bool) & Is the scene's primary focus is an intersection? True if the image centres on a junction, roundabout, or traffic signals. & iRAP: Intersection type (72--78) [Context]. Austroads: H.5 layout/spacing (136--137). HSM: Ch.~14. FHWA~RSA: Ch.~8 junctions & Identifies junction conflict nodes and turning interactions~\cite{elvik_handbook_2009}\cite{quistberg_multilevel_2015} \\
\texttt{is\_\allowbreak motorway\_\allowbreak or\_\allowbreak freeway} (bool) & Is this a dual carriageway, controlled-access road with on/off ramps? & iRAP: No direct flag [Context]. Austroads: Speed/marking prompts (125, 147). HSM: Vol.~2 facility types. FHWA~RSA: Ch.~8 facility context & Proxies high-speed, access-controlled corridor regime~\cite{elvik_handbook_2009} \\
\texttt{is\_\allowbreak highway} (bool) & Is this is a major regional or inter-city road, typically high-speed but not a controlled-access motorway? & iRAP: No direct flag [Context]. Austroads: Speed/marking prompts (125, 147). HSM: Ch.~10--11 rural/multilane. FHWA~RSA: Ch.~8 high-speed routes & Proxies high-speed regional corridor exposure and alignment~\cite{hosseinpour_exploring_2014}\cite{haghighi_impact_2018} \\
\texttt{is\_\allowbreak ramp} (bool) & Is this a ramp? (e.g., entry/exit to/from a motorway or freeway)? & iRAP: No direct flag [Context]. Austroads: H.3 ramp sight distance (125). HSM: Ch.~15 interchanges. FHWA~RSA: Ch.~8 merge/diverge ramps & Captures merge/diverge speed differentials at interchanges~\cite{elvik_handbook_2009} \\
\texttt{is\_\allowbreak arterial\_\allowbreak road} (bool) & Is this is a major urban or suburban road designed to carry large volumes of traffic between zones? & iRAP: No direct flag [Context]. Austroads: Speed/marking prompts (125, 147). HSM: Ch.~12 urban/suburban arterials. FHWA~RSA: Ch.~8 arterial context & Proxies multi-lane urban/suburban traffic exposure~\cite{banihashemi_effect_2016}\cite{saha_prioritizing_2015} \\
\texttt{is\_\allowbreak local\_\allowbreak road} (bool) & Is this is a lower-speed street primarily for local access. e.g., a residential street in a suburb or a minor side-road in a rural area.? & iRAP: No direct flag [Context]. Austroads: Speed/marking prompts (125, 147). HSM: Local network screening. FHWA~RSA: Ch.~8 local streets & Proxies low-speed residential access and local-street context~\cite{elvik_handbook_2009} \\
\texttt{number\_\allowbreak of\_\allowbreak lanes} (int, $\ge 1$) & Number of through-travel lanes for one direction of travel. & iRAP: Number of lanes (38--39) [Observable]. Austroads: H.3 lane widths (126). HSM: Ch.~10--12 cross-section. FHWA~RSA: Ch.~8 cross-section & Proxies cross-sectional capacity and exposure~\cite{elvik_handbook_2009}\cite{haghighi_impact_2018} \\
\texttt{visual\_\allowbreak clearity\_\allowbreak score} (int, 0--100) & Measures cognitive load from non-essential visual information. Focuses on advertising, sign clutter, and busy architecture. 0 for an environment with high visual noise and many distractions; 100 for a visually simple and clean environment. & iRAP: No direct attribute [Judgement]. Austroads: H.3/H.4/H.7 visibility \& clutter (124, 127, 129, 144). FHWA~RSA: Ch.~8 sightlines \& distractions & Visual clutter raises cognitive workload and slows hazard reaction~\cite{edquist_effects_2012}\cite{oviedo-trespalacios_impact_2019} \\
\texttt{shoulder\_\allowbreak quality\_\allowbreak score} (int, 0--100) & Assesses the quality of the emergency refuge area. 0 for no shoulder or a narrow, soft, and unstable road edge; 100 for a wide, fully sealed, flat shoulder. & iRAP: Paved shoulders (70--71) [Proxy]. Austroads: H.3/H.4 shoulder width/drop-offs (126--127, 132). HSM: Secs.~13.4--13.5. FHWA~RSA: Ch.~8 shoulders & Wide, sealed shoulders provide run-off-road recovery space~\cite{elvik_handbook_2009}\cite{hosseinpour_exploring_2014}\cite{haghighi_impact_2018} \\
\texttt{road\_\allowbreak curvature\_\allowbreak score} (int, 0--100) & Assesses the apparent curvature of the road. 0 for a road that is completely straight with no curves; 100 for a road with very tight curves or switchbacks. & iRAP: Curvature (51--53) [Proxy]. Austroads: H.3/H.7 curves \& warning signs (125--126, 145). HSM: Sec.~13.6 alignment. FHWA~RSA: Ch.~8 alignment & Tighter horizontal curves elevate loss-of-control risk~\cite{elvik_handbook_2009}\cite{banihashemi_effect_2016}\cite{wang_effects_2023}\cite{cafiso_crash_2021} \\
\texttt{road\_\allowbreak surface\_\allowbreak condition\_\allowbreak score} (int, 0--100) & Assesses the physical integrity and smoothness of the road surface. 0 for a surface with severe, hazardous defects (large potholes, deep corrugations); 100 for a perfectly smooth, new surface. & iRAP: Road condition (55--56) [Proxy]. Austroads: H.4 pavement defects/edges (132). FHWA~RSA: Ch.~8 pavement surface & Roughness, rutting, and low friction impair braking and control~\cite{elvik_handbook_2009}\cite{cafiso_crash_2021}\cite{hussein_effect_2021} \\
\texttt{pavement\_\allowbreak marking\_\allowbreak quality\_\allowbreak score} (int, 0--100) & Assesses the clarity and condition of all painted markings (lane lines, edge lines, symbols, text). 0 for markings that are completely faded, missing, or confusing; 100 for markings that are bright, crisp, and unambiguous. & iRAP: Delineation (47--48) [Proxy]. Austroads: H.7 line markings (144--147). HSM: Sec.~13.8 delineation. FHWA~RSA: Ch.~8 pavement markings & Clear lane and edge delineation aids trajectory guidance~\cite{elvik_handbook_2009} \\
\texttt{footpath\_\allowbreak quality\_\allowbreak score} (int, 0--100) & Assesses the provision and quality of pedestrian footpaths. 0 for no footpaths or footpaths that are broken, narrow, and unusable; 100 for footpaths that are wide, smooth, continuous, and separated from traffic. & iRAP: Sidewalk provision (95--97) [Proxy]. Austroads: H.6 walking/cycling (141--143). HSM: Ch.~16 pedestrian facilities. FHWA~RSA: Ch.~8 pedestrian continuity & Continuous footpaths separate pedestrians from motor traffic~\cite{elvik_handbook_2009}\cite{quistberg_multilevel_2015} \\
\texttt{crosswalk\_\allowbreak quality\_\allowbreak score} (int, 0--100) & Assesses the provision and quality of marked pedestrian crossings. 0 for no marked crossings where expected, or if they are completely faded; 100 for high-visibility, well-maintained crossings (e.g., zebra, signalised). & iRAP: Crossing facility/quality (87--93) [Proxy]. Austroads: H.5/H.6 crossings (139, 142--143). HSM: Ch.~14, 16. FHWA~RSA: Ch.~8 crossings & Marked crossing design governs pedestrian visibility and conflicts~\cite{zegeer_safety_2005}\cite{soilan_safety_2018}\cite{quistberg_multilevel_2015} \\
\texttt{access\_\allowbreak point\_\allowbreak safety\_\allowbreak score} (int, 0--100) & Assesses the safety impact of frequent access points like driveways and minor junctions. A lower density and better design of access points results in a higher safety score. 0 for an extremely high density of uncontrolled access points creating constant conflict potential; 100 for a segment with no access points (fully access-controlled) or only well-managed ones. & iRAP: Property access points (82--83) [Proxy]. Austroads: H.3/H.4 driveway access (125, 132). HSM: Ch.~10, 12, 13 driveway density. FHWA~RSA: Ch.~8 access management & Driveway density multiplies turning and angle conflicts~\cite{gluck_impacts_1999}\cite{hosseinpour_exploring_2014}\cite{haghighi_impact_2018} \\
\end{tblr}
{\par\vspace{2pt}\footnotesize\raggedright \textit{Note:} Field names, types, bounds, and wording match the exact Pydantic \texttt{RoadSafetyPerception} schema sent to the API. Auditing and rating standards map printed pages in the iRAP Drive-on-the-Left Coding Manual~\cite{irap_irap_2026} (with retrospective schema role in brackets: Context, Observable, Proxy, Judgement), Austroads Guide to Road Safety Part~6~\cite{hillier_guide_2022}, the AASHTO \textit{Highway Safety Manual} (HSM)~\cite{aashto_highway_2010}, and the FHWA \textit{Road Safety Audit Guidelines} (FHWA~RSA)~\cite{fhwa_rsa_2006}. This crosswalk records retrospective topical alignment and does not convert LMM outputs into official iRAP Star Ratings, HSM Crash Modification Factors, or formal road safety audit scores.\par}
\end{table*}

{
For every road segment, a single API request passed two ordered rectilinear images (the forward-facing view followed by the 180\textdegree{} rear-facing view, $6656 \times 3328$ pixels, 90\textdegree{} HFOV in the Sunbury extraction) together with the verbatim text instruction below:
\begin{quote}\itshape\footnotesize
You are an expert road safety analyst and traffic engineer specializing in road environments. Your analysis is precise, objective, and based strictly on the visual evidence provided in both the front and rear-facing images provided.The first image is front facing view and the second image is the rear facing view.Your task is to analyse the provided front and rear-facing images to understand the complete road environment at this location. Synthesize the information from both views to classify and rate the environment. Read the definitions carefully to make the correct choice and rating.
\end{quote}

Requests used \texttt{gemini-2.5-flash}~\cite{comanici_gemini_2025} (\texttt{temperature = 0.0}, \texttt{response\_\allowbreak mime\_\allowbreak type = "application/json"}, Pydantic \texttt{RoadSafety\allowbreak Perception} \texttt{response\_\allowbreak schema}), enforcing \texttt{boolean} and \texttt{integer} types with bounds $\ge 1$ for lane count and 0--100 for scores. Table~\ref{tab:schema_crosswalk} lists the exact JSON keys (including \texttt{visual\_clearity\_score}), types, bounds, and verbatim descriptions for the 15 Table~\ref{variables_summary_stats} fields alongside the retrospective standards crosswalk and safety rationale. Following retirement of \texttt{gemini-2.5-flash} (2026-10-20), archived JSON responses preserve all Sunbury and Gisborne runs, while external tests (Section~\ref{subsec:portability}) queried \texttt{gemini-3.5-flash-lite}~\cite{google_deepmind_gemini_2026a} under the same prompt and schema.
}

\section*{Acknowledgement}
The authors would like to acknowledge the reviewers for their constructive feedback and insightful comments, which significantly improved both the quality of the paper and the clarity of its presentation.

\printbibliography

\end{document}